\documentclass[10pt,twocolumn,letterpaper]{article}
\usepackage{cvpr}              
\usepackage[T1]{fontenc}
\renewcommand*{\cvprtenhv}{%
  \fontencoding{T1}\fontfamily{phv}\fontseries{b}\fontshape{n}%
  \fontsize{8}{\baselineskip}\selectfont}
\usepackage{multirow,tabularx,siunitx,needspace}
\usepackage{fvextra}
\ifdefined\DeclareUnicodeCharacter
  \DeclareUnicodeCharacter{2192}{\ensuremath{\rightarrow}}
\else
  \usepackage{newunicodechar}
  \newunicodechar{→}{\ensuremath{\rightarrow}}
\fi
\fvset{frame=lines,framerule=0.3pt,framesep=3pt,breakafter={._}}

\newcommand{\bench}{\textsc{CoSpatial-Bench}}

\usepackage{tcolorbox}
\tcbuselibrary{breakable,skins}
\newtcolorbox{promptbox}[1][]{
  enhanced,
  breakable,
  colback=gray!8,
  colframe=gray!35,
  boxrule=0.5pt,
  arc=2mm,
  left=3mm,
  right=3mm,
  top=2mm,
  bottom=2mm,
  colbacktitle=gray!8,
  coltitle=black,
  fonttitle=\bfseries,
  titlerule=0pt,
  lines before break=6,
  before upper={\fvset{frame=none}},
  #1
}

\definecolor{cvprblue}{rgb}{0.21,0.49,0.74}
\usepackage[pagebackref,breaklinks,colorlinks,allcolors=cvprblue,hypertexnames=false]{hyperref}
\hypersetup{
  pdftitle={Do Large VLMs Understand Spatial Relations? Benchmarking Omni-relation Spatial Understanding},
  pdfauthor={Jiajing Zhou, Guoqing Ma, Shangpin Peng, Weinong Wang, Takashi Isobe, Jun Yu, Xin Li, Wenjie Pei}
}
\def\confName{CVPR}
\def\confYear{2027}
\title{Do Large VLMs Understand Spatial Relations? Benchmarking Omni-relation Spatial Understanding}
\author{
Jiajing Zhou\textsuperscript{1,6,*}\quad Guoqing Ma\textsuperscript{2,*}\quad
Shangpin Peng\textsuperscript{3}\quad Weinong Wang\textsuperscript{4,\ensuremath{\ddagger}}\\
Takashi Isobe\textsuperscript{5}\quad Jun Yu\textsuperscript{1}\quad
Xin Li\textsuperscript{6,\ensuremath{\dagger}}\quad Wenjie Pei\textsuperscript{1,\ensuremath{\dagger}}\\[4pt]
{\small\begin{tabular}{@{}c@{}}
\textsuperscript{1}Harbin Institute of Technology, Shenzhen (hit.edu.cn)\quad
\textsuperscript{2}The Chinese University of Hong Kong, Shenzhen (cuhk.edu.cn)\\
\textsuperscript{3}The Hong Kong University of Science and Technology (ust.hk)\quad
\textsuperscript{4}Xi'an Jiaotong University (xjtu.edu.cn)\\
\textsuperscript{5}Tsinghua University (tsinghua.edu.cn)\quad
\textsuperscript{6}Peng Cheng Laboratory (pcl.ac.cn)\\[2pt]
\textsuperscript{*}Equal contribution.\quad
\textsuperscript{\ensuremath{\dagger}}Corresponding authors.\quad
\textsuperscript{\ensuremath{\ddagger}}Project lead.
\end{tabular}}
}

\makeatletter
\g@addto@macro\@maketitle{\vspace{-24pt}
\begin{minipage}{\textwidth}
\centering
\captionsetup{hypcap=false}
\includegraphics[width=0.95\linewidth]{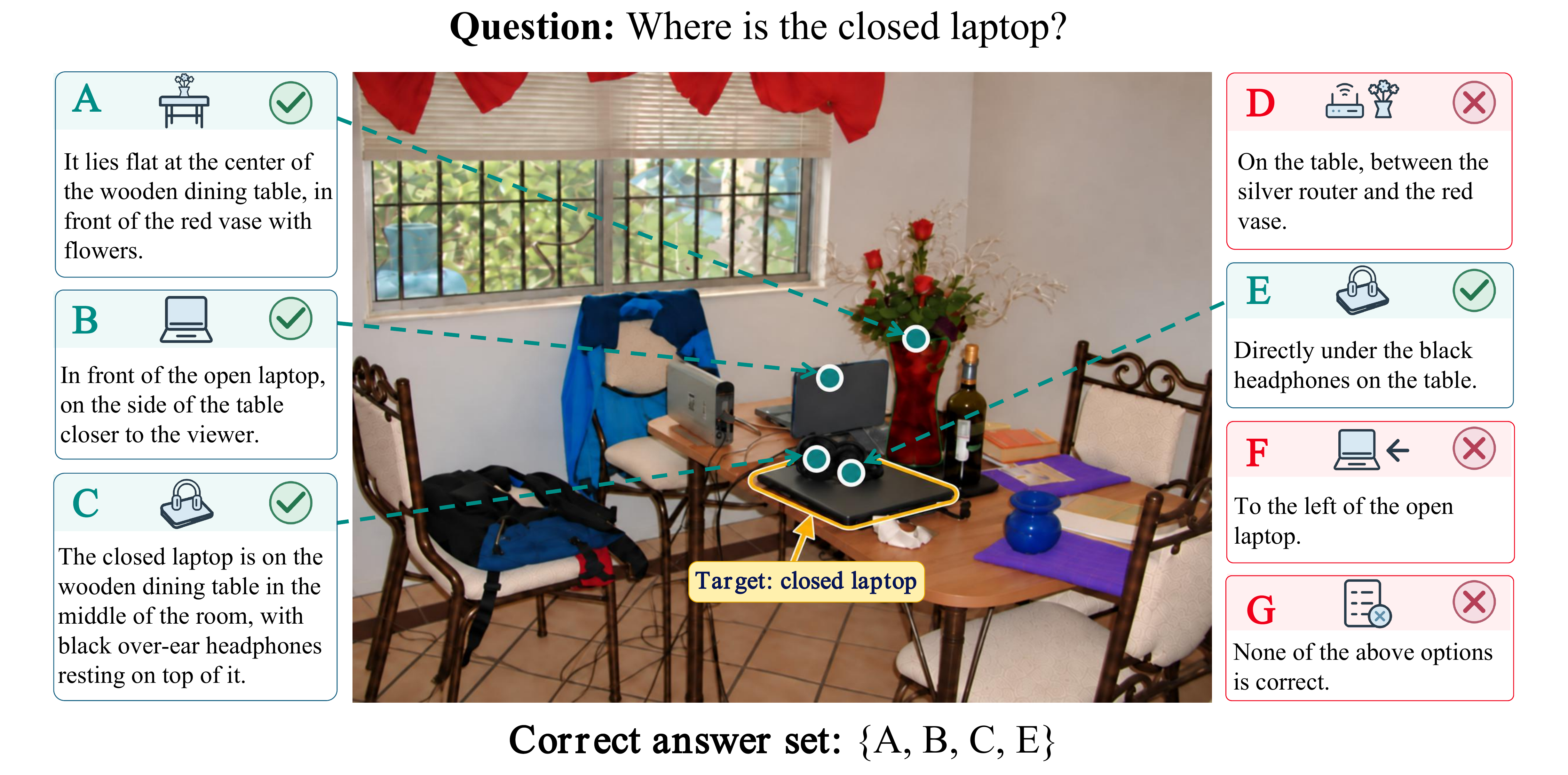}
\captionof{figure}{Coexisting spatial descriptions of the same target. The closed laptop has four valid descriptions with different anchors and levels of detail, giving the gold set $\{\mathrm{A},\mathrm{B},\mathrm{C},\mathrm{E}\}$; D, F, and G are incorrect.}
\label{fig:teaser}
\end{minipage}
\par\medskip
}
\makeatother

\begin{document}
\maketitle
\begin{abstract}
Robotic interaction involves interpreting descriptions of a target relative to different objects and reference frames, yet recognizing one valid description does not establish complete recognition. We introduce \textsc{CoSpatial-Bench} to evaluate relational completeness in vision-language models (VLMs), requiring them to select all and only valid descriptions of one target from a supplied candidate set spanning different spatial relations and reference objects. Valid descriptions must answer the question under the applicable reference frame, with all material claims supported by visual evidence. Across 13 VLMs, the highest exact-match accuracy on the original (Base) benchmark is 33.13\% in our main evaluation setting. On 53.9\% of multi-answer Base questions, Gemini 3.8 Flash selects only valid descriptions but omits other valid ones. Equal exact-match scores also conceal different balances of omissions and false selections. A six-model diagnostic study finds that omissions persist under caption-supported retries; qualitative analyses of recorded model explanations reveal unsupported spatial inferences, disregarded conditions, and added semantic restrictions. These omission and false-selection patterns motivate Penalized Error-Free Coverage (PEFC), a training reward that credits error-free coverage while penalizing false selections. We construct a separate training corpus for a GRPO reward comparison on Qwen3.5-4B. PEFC improves complete-set recognition and error-free coverage while reducing false selections relative to Exact Match and Error-Free Coverage rewards. Our codes are available at {\urlstyle{same}\url{https://github.com/zhouzjj/CoSpatial-Bench}}.
\end{abstract}


\begin{figure*}[t]
\centering
\includegraphics[width=\textwidth]{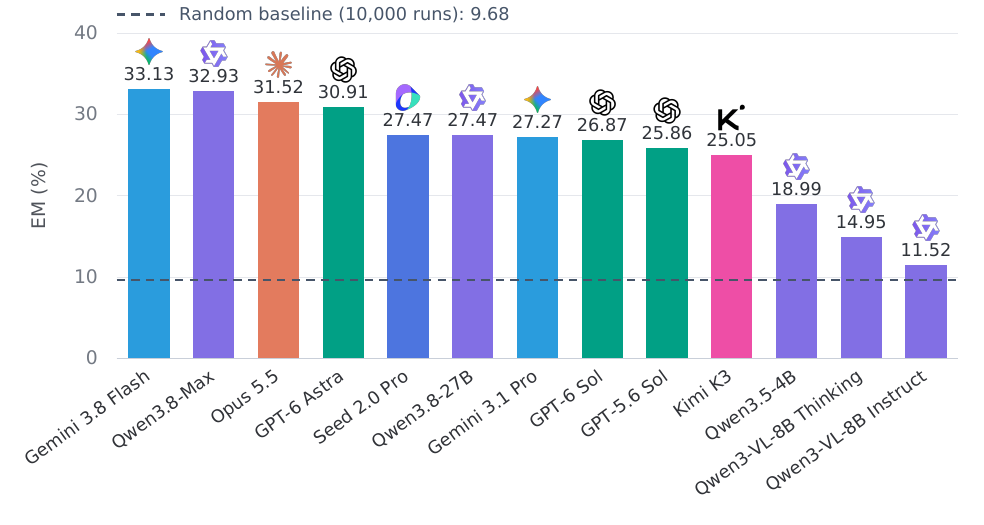}
\caption{Base EM from Table~\ref{tab:recognition_results} on 495 questions with option-order seed 42; models are ranked by EM. The dashed line shows the mean of 10,000 random runs, each uniformly sampling an ordinary-option subset per question and mapping the empty subset to $\bot$.}
\label{fig:base-ranking}
\end{figure*}

\section{Introduction}

A single spatial configuration can support several valid descriptions of the same target. In Figure~\ref{fig:teaser}, the closed laptop is in front of the red vase, in front of the open laptop, and below the headphones. Recognizing one of these relations leaves open whether a model recognizes the others or also accepts an unsupported alternative. Jointly understanding such descriptions matters for embodied tasks, where locating a target relative to one object may need to be reconciled with its position relative to others~\cite{pmlr-v229-huang23b,Song_2025_CVPR}.

Prior work studies relation prediction, quantitative spatial reasoning, situated question answering, and multiple valid spatial labels or answers~\cite{chen2024spatialvlm,ma2023sqa3d,belz2018spatialvoc2k,gong2026space10}. We focus on coexisting valid descriptions of one target across spatial relations, reference objects, and levels of specificity under the applicable reference frame. We use \emph{omni-relation spatial understanding} to describe this joint recognition, and measure relational completeness within the supplied candidate set. The model must verify each description's material conditions and select all and only valid descriptions. Multi-select responses expose omissions and false selections.

We introduce \textsc{CoSpatial-Bench} to assess this ability using supplied descriptions of a fixed target. Its Base variant contains 495 questions and 2,000 human-reviewed descriptions, retaining both correct and incorrect candidates with distinct spatial content. A paired Augmented variant retains the complete-set task while changing referring expressions, viewpoints, or spatial conditions. Exact Match (EM) is the primary metric; Error-Free Coverage (EFC) and False Selection Rate (FSR) characterize valid partial coverage and false acceptance. Our thirteen-model evaluation exposes incomplete recognition: responses can select valid descriptions without any false selection yet omit others from the same candidate set. Similar EM scores also conceal different combinations of omissions and false selections.

To characterize these errors, we combine staged caption support with trajectory-based attribution across six models. Perception captions supply visual facts to initially incorrect responses, and reasoning captions support questions that remain unresolved. The cumulative retries recover additional complete sets, but many remaining responses still omit valid descriptions without accepting incorrect ones. Recorded model explanations illustrate unsupported spatial inferences and failures to enforce stated conditions in false selections, and added semantic restrictions in omissions.

These omissions and false selections motivate a training objective that rewards valid coverage while assigning a cost to unsupported choices. We use \emph{Target-Centered Relational QA Synthesis} (TCR-QAS) to construct a separate training corpus and compare SFT with GRPO~\cite{shao2024deepseekmathpushinglimitsmathematical} on Qwen3.5-4B~\cite{qwen2026qwen35}. Our \emph{Penalized Error-Free Coverage (PEFC)} reward combines valid-coverage credit with a graded false-selection penalty. The reward comparison tests whether training can improve complete-set recognition and error-free coverage together with false-selection control.

Our contributions are threefold:
(1) \textsc{CoSpatial-Bench}, a human-reviewed benchmark of coexisting spatial descriptions with paired variants and complete-set evaluation;
(2) a thirteen-model evaluation and six-model diagnostic study identifying different omission and false-selection profiles at equal EM, and incomplete sets after caption-supported retries; and
(3) TCR-QAS training data and a PEFC reward that yields higher EM and EFC and lower FSR than EM and EFC rewards in our GRPO comparison on Qwen3.5-4B.

\section{Related Work}

\paragraph{Spatial reasoning benchmarks.}
Spatial evaluation tests whether models ground spatial language in scenes, from relation validation to question answering in 3D environments \cite{yang2019spatialsense,liu2023visual,azuma2022scanqa}.
Compositional and situated benchmarks extend this goal to combining relations and interpreting specified viewpoints \cite{hudson2019gqa,ma2023sqa3d,liu2025spatialmqa,li2025viewspatial}.

\paragraph{Multiple valid spatial descriptions.}
Multiple valid spatial labels and answers are established in prior work.
SpatialVOC2K annotates sets of applicable prepositions for ordered object pairs \cite{belz2018spatialvoc2k}.
SpaCE-10 includes compositional questions with five options and two correct answers, requiring both to be selected \cite{gong2026space10}.
\bench{} organizes coexisting descriptions around a fixed target, varying spatial relations, anchors, and detail under the applicable reference frame.
Each description is evaluated as a complete claim, and the number of valid descriptions varies.
Multi-select responses represent the accepted descriptions, enabling joint recognition, omissions, and false acceptance to be measured.
SpatiaLQA instead evaluates generated procedural steps and their preconditions \cite{xie2026spatialqa}, a different output requirement from identifying supplied spatial descriptions.
Appendix~\ref{app:related-comparison} provides the detailed comparison.

\paragraph{Diagnostic interventions and spatial enhancement.}
Evidence-supported diagnosis examines how spatial judgments respond to bounding boxes, scene graphs, and structural inputs \cite{shiri2024empirical,li2026crisp}.
Our staged reference study characterizes recovery of complete answer sets under perceptual and additional reasoning support.
A training-free approach reconstructs 3D object meshes from a single image and iteratively synthesizes informative viewpoints to support visual chain-of-thought reasoning~\cite{chen2026enhancingmllmspatialunderstanding}.
Learning approaches seek to improve spatial performance through dedicated supervision \cite{chen2024spatialvlm,ray2025sat} or spatial reinforcement learning \cite{ma2025spatialreasoner}.
Our TCR-QAS and GRPO study compares EM, EFC, and PEFC rewards for joint valid-set selection under the benchmark protocol.

\section{CoSpatial-Bench}

\subsection{Task Formulation}

We operationalize omni-relation spatial understanding through complete valid-set selection among supplied descriptions of one target. Given an image $I$, a question $q$, and ordinary descriptions $A=\{a_1,\ldots,a_m\}$, the model predicts a set $S\subseteq\{1,\ldots,m,\bot\}$. Let $G_{\mathrm{ord}}$ contain the indices of correct ordinary options and $\bot$ denote ``None of the above options is correct.'' The gold set is
\begin{equation}
G =
\begin{cases}
G_{\mathrm{ord}}, & G_{\mathrm{ord}}\neq\varnothing,\\[3pt]
\{\bot\}, & G_{\mathrm{ord}}=\varnothing.
\end{cases}
\end{equation}

\paragraph{Candidate validity.}
We assess each candidate as a whole, considering whether the image supports its spatial relation and essential qualifiers under the applicable reference frame. Unique localization is not required. They may differ in relation, reference object, or specificity. We follow the question's frame requirements, then explicit option directions; otherwise, we prioritize identifiable intrinsic object orientations, scene structure, then image coordinates (Appendix~\ref{app:prompt-multiselect}).

\begin{figure*}[t]
    \centering
    \includegraphics[width=\linewidth]{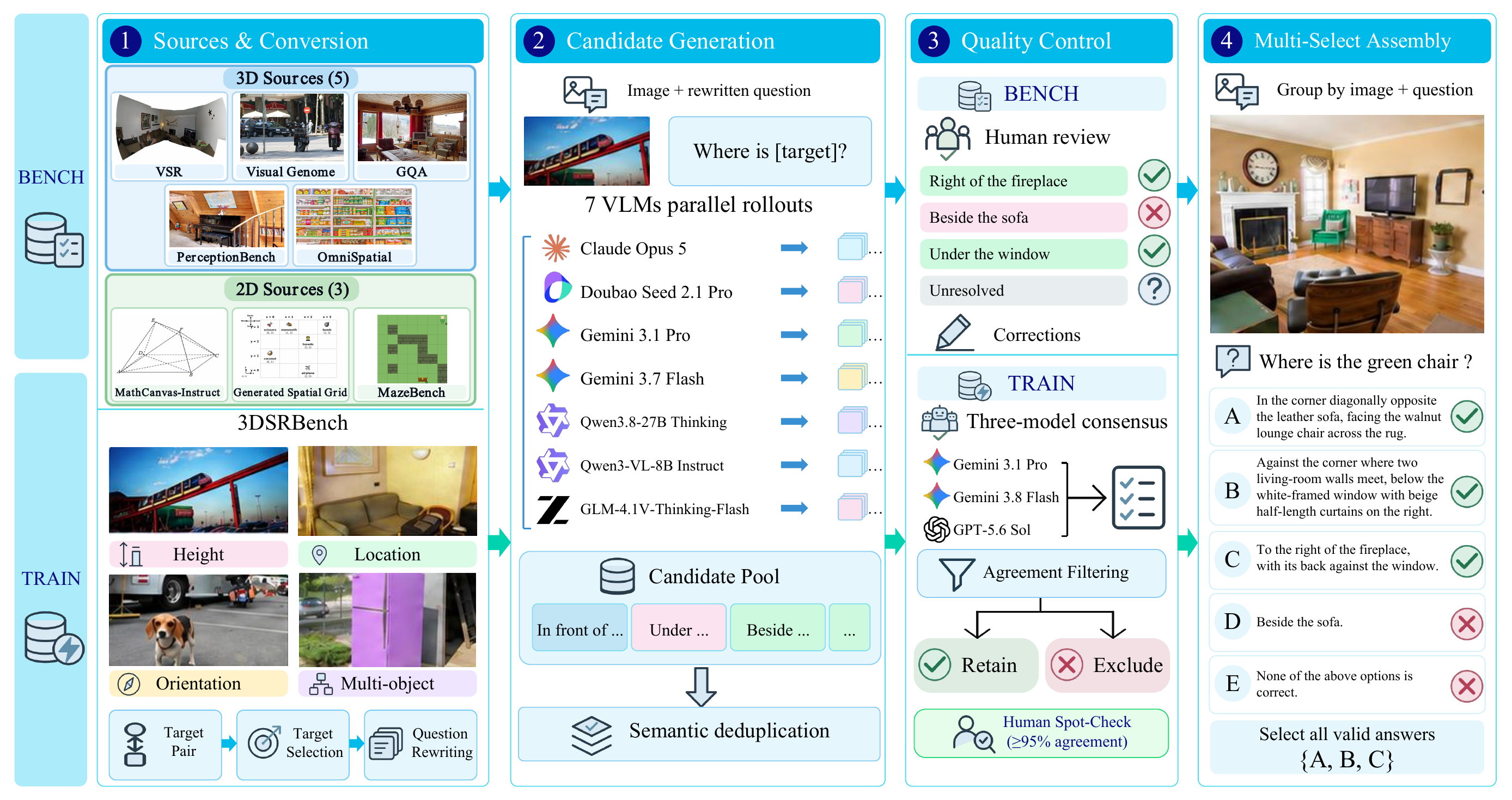}
    \caption{Construction pipelines for \textsc{CoSpatial-Bench} and TCR-QAS training data, from candidate generation and quality control to multi-select question assembly.}
    \label{fig:construction-pipeline}
\end{figure*}

\subsection{Benchmark Construction}

\paragraph{Candidate generation.}
Human annotators select images from eight sources and formulate questions about targets admitting multiple valid descriptions. Seven VLMs generate candidates for each fixed target, varying spatial anchors and detail (Figure~\ref{fig:construction-pipeline}). Semantic clustering guides human removal of equivalent paraphrases while preserving distinct spatial descriptions (Appendix~\ref{app:candidate-construction}).

\paragraph{Human review.}
Two reviewers apply the above validity criteria, retaining both correct and incorrect candidates with agreed labels and discarding disputed candidates. Grouping by image, question, and target yields 495 Base questions with 2,000 ordinary options (Appendix~\ref{app:annotation-quality}).

\paragraph{Paired transformations.}
Each Base question has a paired Augmented version: attribute-based references replace the target name with a functional or property description while preserving the options and their validity; person-centered pairs switch to a depicted person's body frame; and counterfactual horizontal mirrors change directional descriptions while leaving the displayed image and coordinate labels fixed. Each version uses its own reviewed answer set (Appendix~\ref{sec:augmented-results}).

\begin{figure}[t]
    \centering
    \includegraphics[width=\linewidth]{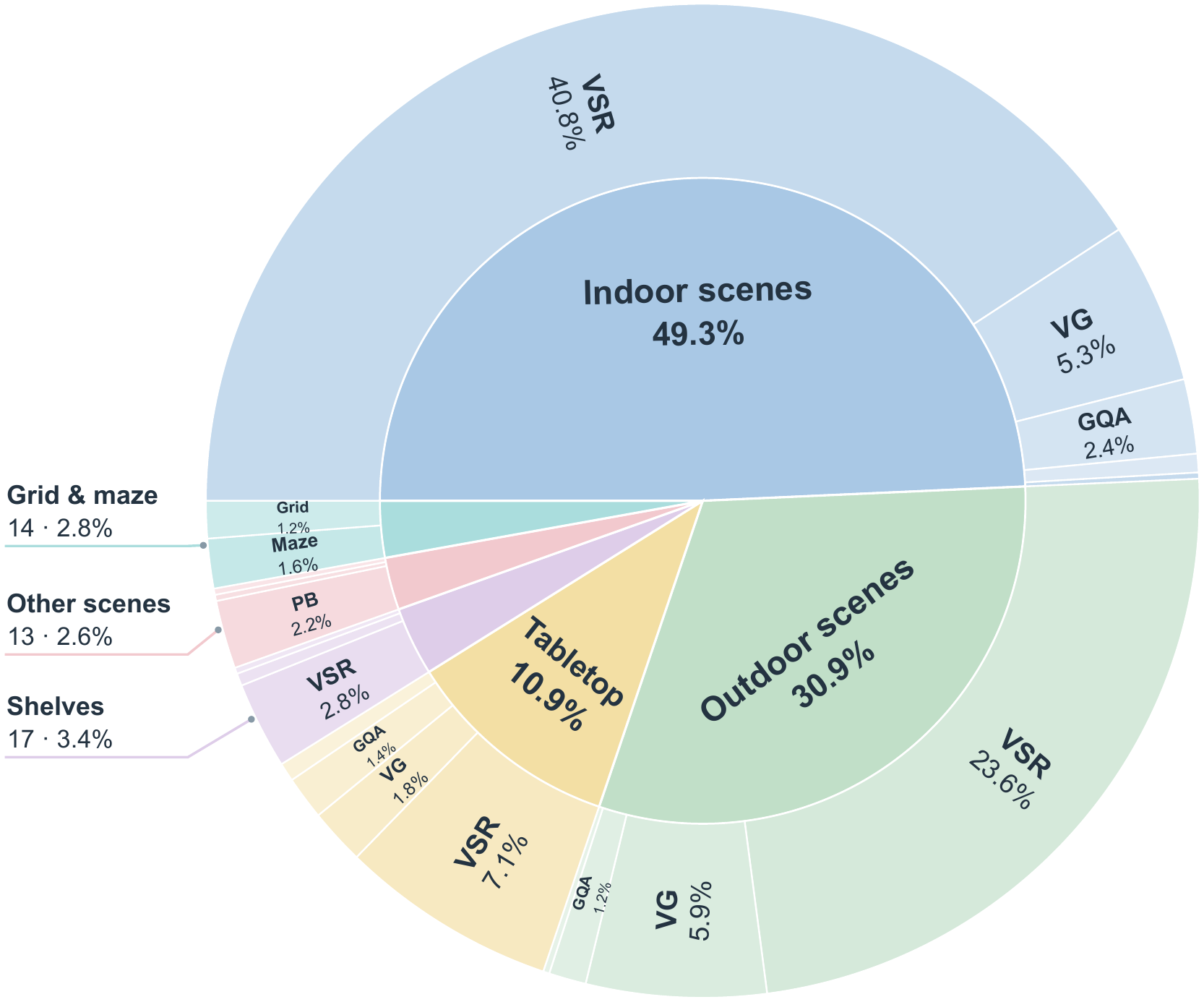}
    \caption{Scene families (inner ring) and sources within each family (outer ring).}
    \label{fig:bench-distribution}
\end{figure}

\paragraph{Dataset composition.}
Multiple correct ordinary options occur in 317 Base questions (64.0\%) and 302 Augmented questions (61.0\%); Table~\ref{tab:data} summarizes dataset sizes and labels. Ordinary candidate counts range from one to eight, with four the most common count in both variants. Base also includes 130 single-answer and 48 none-of-the-above questions, covering different answer-set sizes. Among the 317 multi-answer Base questions, 303 include at least one pair of gold descriptions with different spatial relations, and 310 include at least one pair with different reference objects. Strict refinement, where a valid description adds a narrower spatial constraint to another, occurs in 43 Base questions. Figure~\ref{fig:bench-distribution} shows scene and source composition. Appendices~\ref{app:option-counts} and~\ref{app:semantic-diversity} report option-count and four-dimensional semantic distributions; Appendix~\ref{app:data-sources} gives source counts.

\begin{table*}[t]
    \centering
    \caption{
        Dataset sizes and label distributions. Candidate counts, candidate labels, and question-composition categories refer to ordinary options, excluding ``None of the above.''
    }
    \label{tab:data}

    \small

    \sisetup{
        group-separator = {,},
        group-minimum-digits = 4
    }

    \begin{tabular*}{\linewidth}{
        @{\extracolsep{\fill}}
        l
        S[table-format=4.0]
        S[table-format=4.0]
        *{5}{S[table-format=2.1]}
        @{}
    }
        \toprule
        \multirow{2}{*}{\textbf{Dataset}}
        & \multicolumn{2}{c}{\textbf{Size}}
        & \multicolumn{2}{c}{\textbf{Candidate labels (\%)}}
        & \multicolumn{3}{c}{\textbf{Question composition (\%)}} \\
        \cmidrule(lr){2-3}
        \cmidrule(lr){4-5}
        \cmidrule(l){6-8}
        &
        {Questions} & {Candidates}
        & {Correct} & {Incorrect}
        & {All correct} & {Mixed} & {All incorrect} \\
        \midrule
        Base
        & 495 & 2000
        & 51.6 & 48.4
        & 19.0 & 71.3 & 9.7 \\
        Augmented
        & 495 & 2021
        & 48.8 & 51.2
        & 17.6 & 70.9 & 11.5 \\
        Training pool
        & 1786 & 8288
        & 52.9 & 47.1
        & 24.2 & 71.8 & 4.0 \\
        \bottomrule
    \end{tabular*}
\end{table*}

\subsection{TCR-QAS Training Data}

Target-Centered Relational QA Synthesis (TCR-QAS) reformulates relation-level 3DSRBench annotations into target-localization questions with spatial anchors to build a separate training corpus. The same seven VLMs generate candidates; three VLMs independently label them, and only unanimous labels are retained, yielding 1,786 questions for SFT and GRPO. The pool contains 8,288 ordinary options; 1,282 questions mix correct and incorrect candidates, providing within-question supervision for valid coverage and false-selection control. Human reviewers audit 500 sampled questions, with 95\% candidate-label agreement. Appendices~\ref{app:annotation-quality} and~\ref{app:training-subset} detail the labelers, pool statistics, and separation from the benchmark.

\section{Experiments}
\label{sec:experiments}

We examine how often responses recover only part of the valid set, how omissions and false selections differ among models with similar EM, and which errors remain under caption support. We then inspect recorded judgments and test whether post-training improves coverage and false-selection control together.

\subsection{Evaluation Setup and Metrics}
\label{sec:evaluation}

We evaluate thirteen VLMs on 495 questions each from Base and Augmented. Models receive the image, question, and all options, including ``None of the above options is correct,'' and return JSON with \texttt{reasoning} followed by \texttt{selected\_options}. Scores use only the selected set. Main results use option-order seed 42. Appendices~\ref{app:metric-conventions} and~\ref{app:option-order} give model settings and alternate-order results.

Let $G_i$ and $S_i$ denote the gold and selected sets for question $i$. The gold set is always nonempty. EM and EFC include $\bot$, whereas FSR counts only ordinary options. All three metrics are reported separately for Base and Augmented on a 0--100 scale.

\paragraph{Exact match.}
Our primary metric, Exact Match (EM), is the percentage of questions for which the predicted set exactly matches the gold answer set. With $N=495$ for each variant,
\begin{equation}
\operatorname{EM}
= \frac{100}{N}\sum_{i=1}^{N}\mathbf{1}\!\left[S_i=G_i\right].
\end{equation}

\paragraph{Error-Free Coverage.}
Error-Free Coverage (EFC) is an auxiliary metric that credits partial, error-free selections:
\begin{equation}
\begin{aligned}
s(S,G) &=
\begin{cases}
\dfrac{|S|}{|G|}, & \varnothing\neq S\subseteq G,\\[4pt]
0, & \text{otherwise},
\end{cases}\\[6pt]
\operatorname{EFC}
&= \frac{100}{N}\sum_{i=1}^{N}s(S_i,G_i).
\end{aligned}
\end{equation}
EFC credits the fraction of valid options recovered when every selected option is correct; an incorrect selection or empty response yields zero. Questions are weighted equally. Selecting $\bot$ alone receives full credit when no ordinary option is correct.

\paragraph{False Selection Rate.}
We report option-level False Selection Rate (FSR) to measure acceptance
of incorrect spatial descriptions. Let $B_i^{\mathrm{ord}}$ be the set
of incorrect ordinary options for question $i$, and let $a_{ij}=1$ if
option $j$ is accepted as correct and $0$ otherwise. Then
\begin{equation}
\operatorname{FSR}
=100\,\frac{\sum_{i=1}^{N}\sum_{j\in B_i^{\mathrm{ord}}}a_{ij}}
{\sum_{i=1}^{N}|B_i^{\mathrm{ord}}|}.
\end{equation}
FSR pools incorrect ordinary options across questions and excludes $\bot$; lower is better. We interpret it jointly with EM and EFC to distinguish false acceptance from complete recognition and valid partial coverage. Appendix~\ref{app:metric-conventions} gives the evaluation conventions.


\subsection{Benchmark Performance}
\begin{table*}[t]
\centering\small
\caption{VLM performance on Base and Augmented (495 questions each) with option-order seed 42. Rows are ordered by Base EM. Evaluation conventions are detailed in Appendix~\ref{app:metric-conventions}.}
\label{tab:recognition_results}

\begin{tabular*}{\linewidth}{@{\extracolsep{\fill}}lcccccc@{}}
\toprule
\multirow{2}{*}{\textbf{Model}} & \multicolumn{3}{c}{\textbf{Base (\%)}} & \multicolumn{3}{c}{\textbf{Augmented (\%)}} \\
\cmidrule(lr){2-4}\cmidrule(lr){5-7}
& \textbf{EM}$\boldsymbol{\uparrow}$ & \textbf{EFC}$\boldsymbol{\uparrow}$ & \textbf{FSR}$\boldsymbol{\downarrow}$ & \textbf{EM}$\boldsymbol{\uparrow}$ & \textbf{EFC}$\boldsymbol{\uparrow}$ & \textbf{FSR}$\boldsymbol{\downarrow}$ \\
\midrule
Gemini 3.8 Flash High & \underline{\textbf{33.13}} & \underline{\textbf{49.94}} & 19.50 & 27.88 & \underline{\textbf{45.74}} & 16.73 \\
Qwen3.8-Max & 32.93 & 41.08 & 42.21 & 32.12 & 41.66 & 38.01 \\
Claude Opus 5.5 High & 31.52 & 42.67 & 38.08 & \underline{\textbf{33.13}} & 44.05 & 31.14 \\
GPT-6 Astra High & 30.91 & 39.16 & 44.99 & 26.67 & 33.69 & 48.74 \\
Doubao Seed 2.0 Pro High & 27.47 & 42.33 & \underline{\textbf{18.06}} & 25.25 & 39.22 & \underline{\textbf{16.25}} \\
Qwen3.8-27B & 27.47 & 36.95 & 42.52 & 25.25 & 39.37 & 30.08 \\
Gemini 3.1 Pro High & 27.27 & 41.12 & 30.44 & 28.89 & 42.73 & 23.60 \\
GPT-6 Sol High & 26.87 & 35.73 & 52.84 & 27.47 & 35.18 & 45.55 \\
GPT-5.6 Sol High & 25.86 & 32.48 & 57.69 & 26.46 & 32.24 & 52.71 \\
Kimi K3 High & 25.05 & 36.43 & 44.89 & 25.05 & 37.41 & 34.72 \\
Qwen3.5-4B & 18.99 & 30.89 & 39.42 & 18.38 & 28.04 & 39.26 \\
Qwen3-VL-8B Thinking & 14.95 & 27.65 & 38.70 & 15.56 & 30.39 & 33.66 \\
Qwen3-VL-8B Instruct & 11.52 & 27.22 & 36.02 & 9.90 & 25.15 & 31.24 \\
\bottomrule
\end{tabular*}
\end{table*}

\paragraph{Complete-set recognition remains limited.}
The highest reported EM is 33.13 on both Base and Augmented, achieved by Gemini 3.8 Flash and Claude Opus 5.5, respectively (Table~\ref{tab:recognition_results}). These scores exceed the random baselines of 9.68 and 9.42, yet complete, error-free recognition succeeds on only about one-third of the questions.

\paragraph{Partial recognition does not ensure complete recovery.}
All thirteen models have higher EFC than EM on Base, indicating that error-free incomplete selections occur across models. In Flash's initial diagnostic responses ($C_0$), 82 of the 317 multi-answer Base questions are exact and another 171 yield nonempty, error-free proper subsets. In more than half of these questions, it therefore accepts valid descriptions while omitting others from the same candidate list. Qwen3.8-27B likewise produces 85 error-free incomplete sets, contributing 9.47 EFC points beyond its EM score. Complete-set evaluation exposes omissions that crediting any one valid description would leave unpenalized.

With exactly four ordinary candidates, Flash's EM is 42.11 on 38 single-answer questions and 18.31 on 71 multi-answer questions, while EFC is 42.11/47.30 and FSR is 21.05/17.71, respectively. In the multi-answer group, 43 responses are error-free but incomplete and only 13 are exact. Even at the same candidate count, lower false acceptance therefore accompanies weaker complete-set recognition; partial recovery accounts for the higher EFC. Appendix~\ref{app:answer-set-size} reports the full breakdown.

\paragraph{Similar EM conceals different selection errors.}
Qwen3.8-27B and Doubao Seed both recover 136 exact sets (EM 27.47), but 27B has lower EFC (36.95 versus 42.33) and higher FSR (42.52 versus 18.06). It accepts 412 incorrect ordinary options versus 175 for Seed, while omitting fewer correct ones (251 versus 498). Seed therefore obtains more error-free partial coverage, whereas 27B recovers more correct options overall but accepts more incorrect ordinary options. Equal EM thus conceals different balances of omissions and false acceptance.

\paragraph{Performance across transformation groups.}
Qwen3.8-Max's aggregate EM changes from 32.93 to 32.12, but results vary by transformation (Appendix~\ref{sec:augmented-results}). On 142 person-centered pairs, EM/EFC fall by 3.52/1.39 points despite 11.82 lower FSR. Of the 29 mirror pairs, eight have exact answers only on Base and two only on Augmented. Exact matches fall from 23 to 17, a 20.69-point EM drop; EFC falls by 15.52 points and FSR rises by 7.95. The 324 attribute-reference pairs instead gain 2.16 EM and 2.88 EFC points. These opposing shifts are obscured by the aggregate.

\subsection{Error Attribution}
\label{sec:ref-results}
\label{sec:attribution-method}

\begin{figure*}[!t]
\centering
\includegraphics[width=\linewidth]{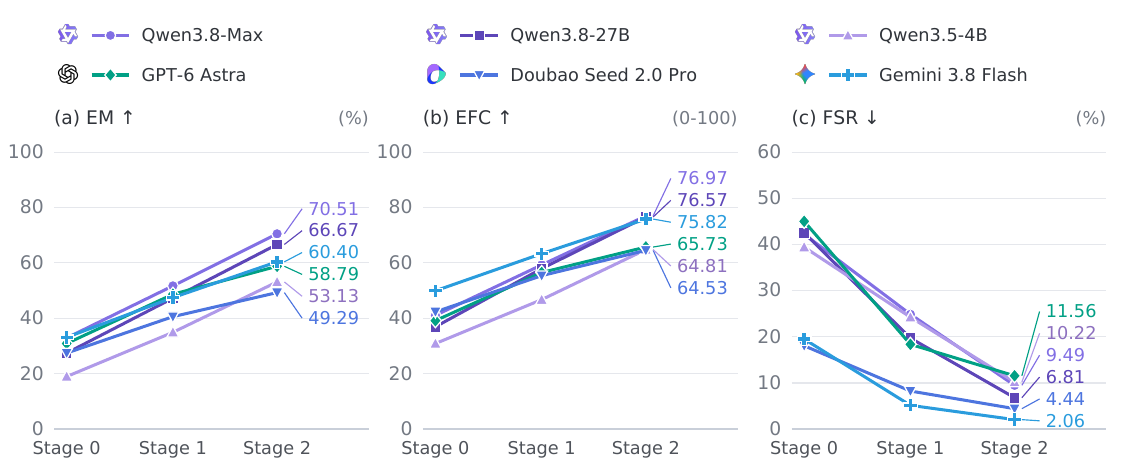}
\caption{Caption interventions on Base (495 questions). Stage 0: responses without captions ($C_0$). Stage 1: add a perception caption to original errors ($P$). Stage 2: add both perception and reasoning captions to remaining errors ($PR$). Exact answers are retained between stages.}
\label{fig:intervention_results}
\end{figure*}

\paragraph{Diagnostic protocol.}
$C_0$ reuses the six models' caption-free Base responses in Table~\ref{tab:recognition_results}. Incorrect answers are retried with a perception caption ($P$), then with both perception and reasoning captions ($PR$) if still incorrect. Retries use fresh whole-question contexts; earlier exact answers are retained (Figure~\ref{fig:intervention_results}; Appendix~\ref{app:question-cascade}). These cumulative results combine caption support, additional retries, and retention of exact answers; they do not isolate the effect of caption content.

\paragraph{Supported answers still exhibit incomplete coverage.}
Final cumulative EM ranges from 49.29 to 70.51 across the six models. Flash has 299 exact sets, and 151 of its 196 final non-exact responses are nonempty proper subsets of the gold set. Qwen3.8-27B similarly retains 89 error-free incomplete sets among 165 non-exact responses, with 177 omitted correct ordinary options despite FSR of 6.81. Incomplete coverage remains prominent after false acceptance is reduced (Appendix~\ref{app:set-outcomes}).

\paragraph{Trajectory-based error attribution.} about their spatial implications. Attribution examines errors in the original trajectory and, where available, how these judgments change under support. When $P$ is correct, we compare $C_0$ with $P$. If only $PR$ is correct, we compare $C_0$ with $PR$; the outcome of $P$ determines this branch, but its trajectory is not supplied for attribution. If both interventions fail, attribution uses only the image, question, gold answers, and $C_0$ trajectory. Claude Opus 5.5 provides automatic attributions. Human reviewers primarily examine cases flagged by the evaluator as having insufficient evidence for attribution and supplement the category assignments based on the available evidence. Supporting excerpts distinguish errors in perceived facts from errors in subsequent judgments, grounding assignments to perception (P1--P5), spatial reasoning (R1), or logical and semantic reasoning (R2). Appendices~\ref{app:intervention-protocol} and~\ref{app:prompt-attribution} detail the protocol and prompt.
In whole-question context, we analyze each falsely selected or omitted option in $C_0$ using the explicit \texttt{reasoning} fields of final JSON responses. Each categorized option error receives one label for its earliest verifiable error in $C_0$. The staged support progresses from visual facts to reasoning

\begin{figure}[!t]
\centering
\includegraphics[width=\linewidth]{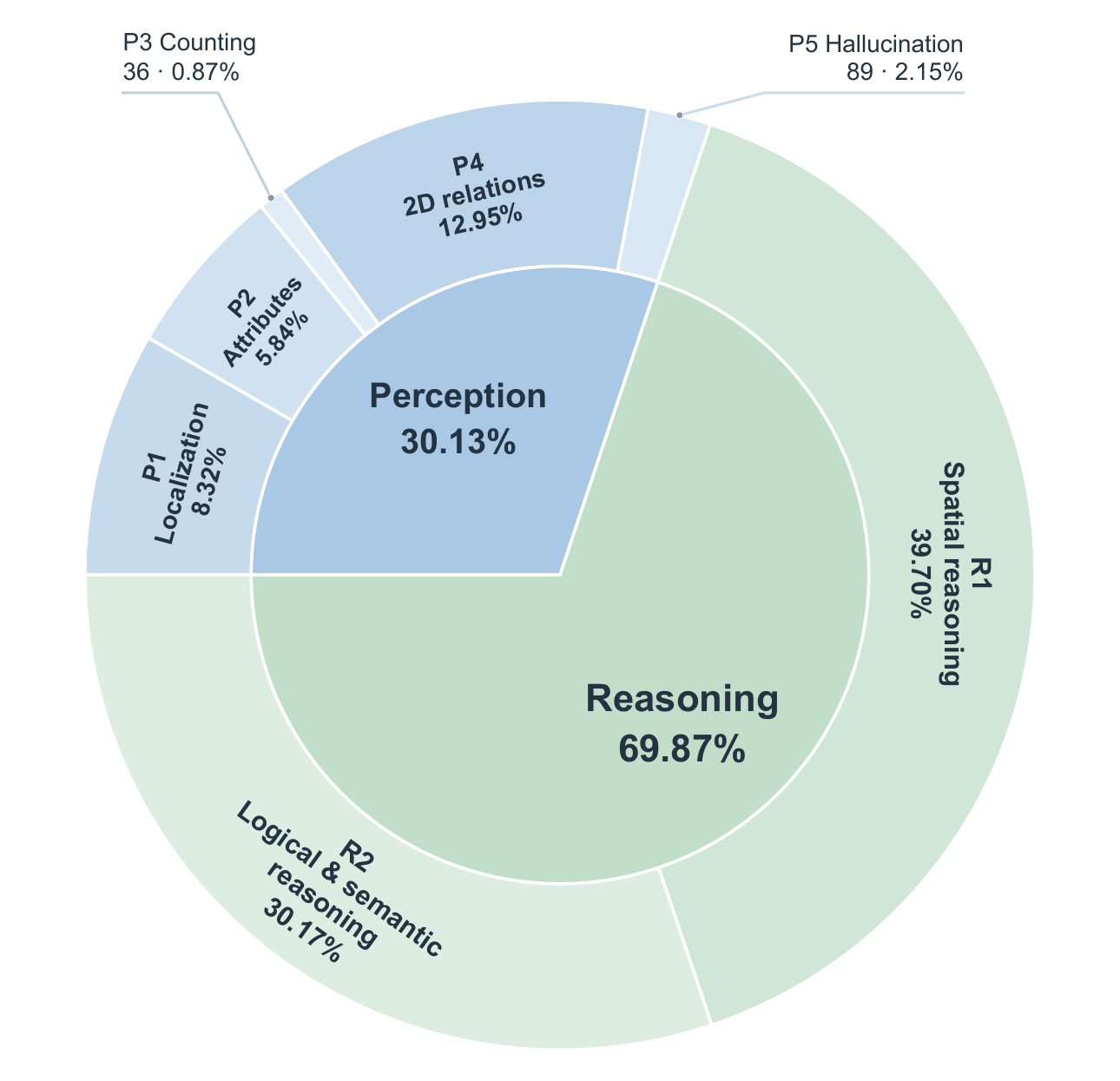}
\caption{Distribution of 4,146 attributed option errors from 2,073 of the 2,124 incorrect original ($C_0$) responses across six models. Inner sectors group perception (P1--P5) and reasoning (R1--R2); outer sectors show the seven categories. Each categorized option error, including errors involving ``None of the above,'' is counted once. Category definitions and counts appear in Table~\ref{tab:attribution-categories}.}
\label{fig:overall-error-categories}
\end{figure}

\paragraph{Error distribution.}
Spatial reasoning (R1) and logical and semantic reasoning (R2) labels are assigned to 69.87\% of the 4,146 categorized option errors (Figure~\ref{fig:overall-error-categories}). Within every model, R1 has a higher false-selection share than R2, but neither category maps exclusively to one error direction: Astra, Qwen3.8-Max, and Qwen3.8-27B have more false selections in both, while Flash and Doubao have more omissions in both (Appendix~\ref{app:attribution-criteria}). At the response level, 1,237 of 2,073 attributed incorrect answers receive only reasoning labels (59.67\%), 433 only perception labels (20.89\%), and 403 both (19.44\%). The following cases illustrate erroneous judgments documented in the model trajectories.

\paragraph{Inferring 3D relations from insufficient evidence.}
In an Astra example, the model locates a worker but accepts that the worker is beneath an aircraft wing because the worker appears lower in the image. The perception-assisted trajectory identifies the worker and lift as closer to the camera and rejects the under-wing claim. The recorded error treats image position as sufficient evidence for a 3D relation: locating the target correctly does not establish the candidate's spatial claim.

\paragraph{Disregarding a contradicted condition.}
For a plastic-bag question, Qwen3.8-27B identifies two tiers of videotapes but accepts an option locating the bag below three tiers. Its trajectory explicitly calls the three-tier claim inaccurate, then treats the remaining location description as sufficient. The error occurs after the relevant fact has been recognized: a contradicted condition is discounted rather than used to reject the option.

\paragraph{Adding conditions that the description does not require.}
A Doubao Seed trajectory illustrates the converse error. It correctly locates a circle and the question-mark shape, yet rejects a valid description referring to ``two small squares'' because the squares do not belong to the ``same small-size category.'' This extra requirement is absent from the option. The omission concerns the description's acceptance conditions, despite correct localization of its objects and their relation.

\paragraph{Omitting a description with a different reference object.}
When asked where the eggs are, Gemini 3.8 Flash returns $\{B\}$ for the gold set $\{B,C\}$. It accepts B, locating the eggs in the large plate to the right of the upside-down teacup. For C (``Beside the small spoon''), its trajectory uses the spoon by the saucer rather than the one beside the egg on the plate, describes it as far away, and rejects the option. Correct grounding through one reference object thus coexists with a missed relation to another.

Across these cases, the selected sets include claims with unsupported conditions or omit valid descriptions, including descriptions using a different spatial anchor. Appendix~\ref{app:attribution-criteria} provides the options, excerpts, and stage outcomes.

\subsection{SFT and GRPO Comparisons}
\label{sec:post-training}

We compare SFT and GRPO~\cite{shao2024deepseekmathpushinglimitsmathematical} on Qwen3.5-4B using the same 1,786-question TCR-QAS training pool to test whether training improves complete recognition, error-free coverage, and false-selection control together. Appendix~\ref{app:rl-details} provides the details.

\paragraph{Reward objectives.}
We compare EM, EFC, and Penalized Error-Free Coverage (PEFC) as GRPO rewards. EM and EFC follow Section~\ref{sec:evaluation} and already withhold credit from responses containing a false selection. PEFC further assigns graded negative feedback to false selections, while retaining coverage credit for error-free selections. It also penalizes empty or invalid outputs and incorrect selections of $\bot$.

Let $\mathcal{O}_{\mathrm{ord}}$ contain the $m$ ordinary options, of which $k$ are correct. Let $TP$ and $FP$ count selected correct and incorrect ordinary options. Define $\mathcal{A}$ as a well-formed, nonempty selection of ordinary options only, and $\mathcal{N}$ as a well-formed selection of $\bot$ alone. Well-formed outputs contain only known, unique option identifiers. Our PEFC reward is
\begin{equation}
R_{\mathrm{PEFC}}=
\begin{cases}
1, & \mathcal{N},\ k=0,\\[2pt]
TP/k, & \mathcal{A},\ FP=0,\ k>0,\\[2pt]
-FP/(m-k), & \mathcal{A},\ FP>0,\\[2pt]
-1, & \text{otherwise}.
\end{cases}
\label{eq:pefc-reward}
\end{equation}

The negative branch divides by all incorrect ordinary options, $m-k$, excluding $\bot$. For well-formed ordinary selections, any false selection activates this branch, and correct selections do not offset the penalty. EFC uses the same positive branches and zero otherwise. Appendix~\ref{app:reward} gives the complete reward cases.

\begin{table}[t]
\centering\small
\caption{Qwen3.5-4B post-training results on Base (0--100 scale). SFT reports mean single-response scores over eight samples per question. Appendix~\ref{app:sft-sampling} gives the sampling details.}
\label{tab:rl_results}
\begin{tabular*}{\linewidth}{@{\extracolsep{\fill}}lrrr@{}}
\toprule
\textbf{Method} & \textbf{EM}$\boldsymbol{\uparrow}$ & \textbf{EFC}$\boldsymbol{\uparrow}$ & \textbf{FSR}$\boldsymbol{\downarrow}$ \\
\midrule
Base Model & 18.99 & 30.89 & 39.42 \\
Answer-only SFT & 19.14 & 29.64 & 46.75 \\
GRPO (EM) & 18.79 & 26.79 & 50.77 \\
GRPO (EFC) & 20.40 & 28.78 & 49.74 \\
\midrule
\textbf{GRPO (PEFC)} & \underline{\textbf{22.02}} & \underline{\textbf{32.70}} & \underline{\textbf{36.22}} \\
\bottomrule
\end{tabular*}
\par\vspace{-15.39pt}
\end{table}

\paragraph{Complete recognition and false acceptance after SFT.}
SFT's small EM increase (18.99 to 19.14) accompanies lower EFC (30.89 to 29.64) and higher FSR (39.42 to 46.75). It therefore shows no joint improvement in complete recognition and false-selection control. The EFC contribution from error-free incomplete responses also falls from 11.90 to 10.50 points. Appendix~\ref{app:sft-sampling} reports the eight-sample comparison.

\paragraph{PEFC balances coverage and false-selection control.}
The EM and EFC rewards yield lower EFC and higher FSR than the untuned model (Table~\ref{tab:rl_results}). EFC reward raises EM by 1.41 points, but lowers EFC by 2.11 and increases FSR by 10.32. The full PEFC reward improves all three: its EM/EFC/FSR differences are $+1.62/+3.92/-13.52$ points relative to EFC reward and $+3.03/+1.81/-3.20$ relative to the untuned model. Decomposing EFC by answer-set outcome, its 1.81-point gain over the untuned model comprises 3.03 more points from exact sets and 1.22 fewer from error-free incomplete responses (11.90 to 10.68). The aggregate improvement is therefore concentrated in complete-set recognition and accompanies lower false acceptance. These results distinguish withholding credit for false selections from penalizing them: the EM and EFC rewards assign such responses zero reward, yet both increase false acceptance after training.

\section{Conclusion}
\textsc{CoSpatial-Bench} evaluates complete valid-set recognition for one target across different spatial relations and reference objects within a supplied candidate set. Error-free incomplete responses show that models can select some valid descriptions and omit others. Similar EM scores can conceal different omission and false-acceptance profiles. Incomplete coverage remains visible under caption-supported retries. Recorded model explanations illustrate unsupported spatial inferences, failures to enforce stated conditions, and the addition of unwarranted conditions. In the reported GRPO comparison on Qwen3.5-4B, PEFC improves complete-set recognition and error-free coverage while reducing false selections relative to the EM and EFC rewards.

\clearpage
\typeout{CVPR-MAIN-CONTENT-PAGES: \number\numexpr\value{page}-1\relax}
\section*{LLM Usage Statement}
\label{sec:llm-usage}
The authors take full responsibility for all submitted content, regardless of any use of LLMs or AI tools. OpenAI (ChatGPT/GPT) was used to obtain reviewer-style feedback on the manuscript. LLMs and AI tools assisted with editing and refining author-produced text; preparing related work and citations; code and implementation; experimental design, execution, and analysis of results; figures, diagrams, and visual materials; synthetic data generation, dataset creation, and annotation; and the refinement and presentation of research ideas, hypotheses, claims, and conclusions.

{
  \small
  \bibliographystyle{ieeenat_fullname}
  \bibliography{main}
}
\onecolumn
\setcounter{page}{1}
\begingroup
\iftoggle{cvprfinal}{}{\nolinenumbers}
\renewcommand{\twocolumn}[1][]{#1}
\maketitlesupplementary
\par
\endgroup
\appendix
\section*{Appendix Contents}
\begingroup
\normalsize
\setlength{\parindent}{0pt}
\setlength{\parskip}{0pt}
\newcommand{\appcontentsline}[3]{%
  \noindent\hspace*{#1}%
  \makebox[3.4em][l]{\hyperref[#2]{\ref*{#2}}}%
  \hyperref[#2]{#3}\nobreak\dotfill
  \hyperref[#2]{\pageref*{#2}}\par
}
\newcommand{\appcontentssection}[1]{%
  \par\addvspace{0.65\baselineskip}%
  {\bfseries\appcontentsline{0pt}{#1}{\nameref*{#1}}}%
}
\newcommand{\appcontentssubsection}[1]{%
  \appcontentsline{1.2em}{#1}{\nameref*{#1}}%
}
\hfill\textit{Page}\par

\appcontentssection{app:related-comparison}

\appcontentssection{app:dataset-details}
\appcontentssubsection{app:data-sources}
\appcontentssubsection{app:option-counts}
\appcontentssubsection{app:candidate-construction}
\appcontentssubsection{app:annotation-quality}
\appcontentssubsection{app:semantic-diversity}
\appcontentssubsection{app:training-subset}

\appcontentssection{sec:augmented-results}
\appcontentssubsection{app:augmented-overall}
\appcontentssubsection{app:efc-seed42}
\appcontentssubsection{app:answer-set-size}
\appcontentssubsection{app:set-outcomes}
\appcontentssubsection{app:option-order}
\appcontentssubsection{app:attribute-augmentation}
\appcontentssubsection{app:viewpoint-augmentation}
\appcontentssubsection{app:mirror-augmentation}

\appcontentssection{app:qualitative-examples}
\appcontentssubsection{app:multiple-valid-answers}
\appcontentssubsection{app:selection-errors}
\appcontentssubsection{app:boundary-cases}

\appcontentssection{app:error-attribution}
\appcontentssubsection{app:question-cascade}
\appcontentssubsection{app:intervention-protocol}
\appcontentssubsection{app:attribution-criteria}

\appcontentssection{app:rl-details}
\appcontentssubsection{app:reward}
\appcontentssubsection{app:rl-configuration}
\appcontentssubsection{app:sft-configuration}
\appcontentssubsection{app:rl-cases}

\appcontentssection{app:prompts-reproducibility}
\appcontentssubsection{app:metric-conventions}
\appcontentssubsection{app:prompt-templates}
\appcontentsline{2.4em}{app:prompt-generation}{Candidate generation}
\appcontentsline{2.4em}{app:prompt-multiselect}{Multi-select evaluation}
\appcontentsline{2.4em}{app:prompt-augmentation}{Question and known-information augmentation}
\appcontentsline{2.4em}{app:caption-inputs}{Whole-question caption inputs}
\appcontentsline{2.4em}{app:prompt-attribution}{Trajectory-based error attribution prompt}
\endgroup


\section{Comparison with Related Benchmarks}
\label{app:related-comparison}

Prior spatial benchmarks include multiple valid relation labels and answers. Table~\ref{tab:benchmark_comparison} compares the spatial content evaluated and the required responses. \bench{} organizes coexisting descriptions around a fixed target and uses multi-select responses to express the accepted description set.

\begin{table}[htbp]
\centering
\small

\caption{Task formulations (a) and diagnostic protocols (b), compared by annotations, required responses, and evaluation inputs. $k$ denotes the number of correct ordinary options.}
\label{tab:benchmark_comparison}
\begin{tabularx}{\textwidth}{@{}>{\raggedright\arraybackslash}p{0.18\textwidth}>{\raggedright\arraybackslash}p{0.18\textwidth}>{\raggedright\arraybackslash}p{0.29\textwidth}>{\raggedright\arraybackslash}X@{}}
\toprule
\multicolumn{4}{@{}l}{\textbf{(a) Task formulations}} \\
\textbf{Dataset} & \textbf{Unit} & \textbf{Response / scoring} & \textbf{Description scope} \\
\midrule
VG \cite{krishna2017visualgenome}
& Regions, objects, pairs
& Graphs, descriptions, QA pairs (annotations)
& Dense scene annotations \\
GQA \cite{hudson2019gqa}
& Compositional image question
& One binary or open answer
& Can combine multiple objects and relations \\
VSR \cite{liu2023visual}
& Image--relation statement
& True/false classification
& One specified relation between two objects \\
SpatialVOC2K \cite{belz2018spatialvoc2k}
& Ordered object pair
& Ranked prepositions; top-$n$ hit and top-1 precision
& Multiple applicable relation labels for a fixed pair \\
SpaCE-10 \cite{gong2026space10}
& Compositional scene question
& Single choice; or 2-of-5 with both required
& Options can concern different objects and multiple claims \\
SpatiaLQA \cite{xie2026spatialqa}
& Procedural spatial question
& Generated steps / dependencies; content and precondition precision, recall, and F1
& Procedure content and ordering \\
\bench{} \textbf{(Ours)}
& Same-target spatial question
& Multi-select: variable, undisclosed $k$; EM, EFC, FSR
& Same-target descriptions varying in relations, anchors, and specificity; all material claims evaluated \\
\bottomrule
\end{tabularx}
\par\smallskip
\begin{tabularx}{\textwidth}{@{}>{\raggedright\arraybackslash}p{0.18\textwidth}>{\raggedright\arraybackslash}p{0.40\textwidth}>{\raggedright\arraybackslash}X@{}}
\toprule
\multicolumn{3}{@{}l}{\textbf{(b) Diagnostic protocols}} \\
\textbf{Study} & \textbf{Evidence and its use} & \textbf{Diagnostic observation} \\
\midrule
Spatial-MM \cite{shiri2024empirical}
& Bounding boxes / scene graphs supplied for spatial QA
& Answer accuracy and reasoning paths \\
MMSI-Bench \cite{yang2026mmsi}
& Gold answers and reference reasoning supplied to an error-analysis judge
& Error categories in model reasoning traces \\
CRISP \cite{li2026crisp}
& Ground-truth / predicted graphs as inputs; QA and graph generation
& Cross-task consistency and effects of structural inputs \\
\bench{} \textbf{(Ours)}
& Initial multi-select response; perception caption, then perception and reasoning captions for questions that remain incorrect
& Complete-set recovery and trajectory-based attribution of original false selections and omissions \\
\bottomrule
\end{tabularx}
\end{table}

\paragraph{Additional distinctions.}
SpatiaLQA evaluates generated procedural steps and their preconditions
using content and precondition precision, recall, and F1 \cite{xie2026spatialqa},
whereas \emph{Looking Beyond the One}
studies visual ambiguity across possible referents \cite{chen2026looking}.
These settings differ from recognizing supplied descriptions of a fixed
target. SpatialScore spans spatial capabilities, modalities, and response
formats \cite{wu2026spatialscore}; What'sUp changes configurations while
retaining object identities, and 3DSRBench uses flips and paired
common/uncommon viewpoints \cite{kamath2023whats,ma2025dsrbench}.

%

\section{Dataset Details and Quality Control}
\label{app:dataset-details}

\subsection{Data Sources and Benchmark Composition}
\label{app:data-sources}

\textsc{CoSpatial-Bench} Base contains 495 questions with 2,000 ordinary
candidate answers: 1,031 correct and 969 incorrect. Appending one ``None of the above options is correct'' option ($\bot$) per question yields 2,495 options, of which
1,079 are correct and 1,416 are incorrect. Augmented contains 495
questions with 2,021 ordinary candidates (987 correct and 1,034
incorrect). Including $\bot$, its 2,516 options comprise
1,044 correct and 1,472 incorrect options.

The benchmark draws images from eight sources (Table~\ref{tab:app-source-composition}); Figure~\ref{fig:bench-distribution} shows the scene and source composition. Augmented uses the same images and target objects, with transformed questions.

\begin{table}[htbp]
\centering
\small
\caption{Source composition of \textsc{CoSpatial-Bench} Base.}
\label{tab:app-source-composition}
\begin{tabular}{@{}lrr@{}}
\toprule
Source & Questions & \% \\
\midrule
VSR & 369 & 74.54 \\
Visual Genome & 64 & 12.93 \\
GQA & 25 & 5.05 \\
PerceptionBench & 19 & 3.84 \\
MazeBench & 8 & 1.62 \\
Generated Spatial Grid & 6 & 1.21 \\
OmniSpatial & 3 & 0.61 \\
MathCanvas-Instruct & 1 & 0.20 \\
\midrule
Total & 495 & 100.00 \\
\bottomrule
\end{tabular}
\end{table}

\subsection{Option-Count Distribution}
\label{app:option-counts}

The number of ordinary candidates $m$ excludes the none-of-the-above option, and $k$ counts gold-correct ordinary candidates. Multiple correct ordinary options occur in 317/495 Base questions (64.0\%) and 302/495 Augmented questions (61.0\%). The $k=0$ questions use only none of the above as the gold answer.

\begin{table}[htbp]
\centering\small
\caption{Number of questions by ordinary-option count $m$ and correct ordinary-option count $k$. Each distribution sums to 495.}
\label{tab:option-counts}\label{tab:app-option-counts}\label{tab:app-valid-option-counts}
\begin{tabular}{@{}llrrrrrrrrr@{}}
\toprule
Count & Variant & 0 & 1 & 2 & 3 & 4 & 5 & 6 & 7 & 8 \\
\midrule
$m$ & Base & -- & 14 & 56 & 118 & 125 & 105 & 49 & 23 & 5 \\
$m$ & Augmented & -- & 13 & 52 & 122 & 123 & 103 & 49 & 27 & 6 \\
\midrule
$k$ & Base & 48 & 130 & 157 & 88 & 47 & 18 & 5 & 1 & 1 \\
$k$ & Augmented & 57 & 136 & 157 & 77 & 44 & 17 & 5 & 1 & 1 \\
\bottomrule
\end{tabular}
\end{table}

\begin{figure}[htbp]
\centering
\includegraphics[width=\linewidth]{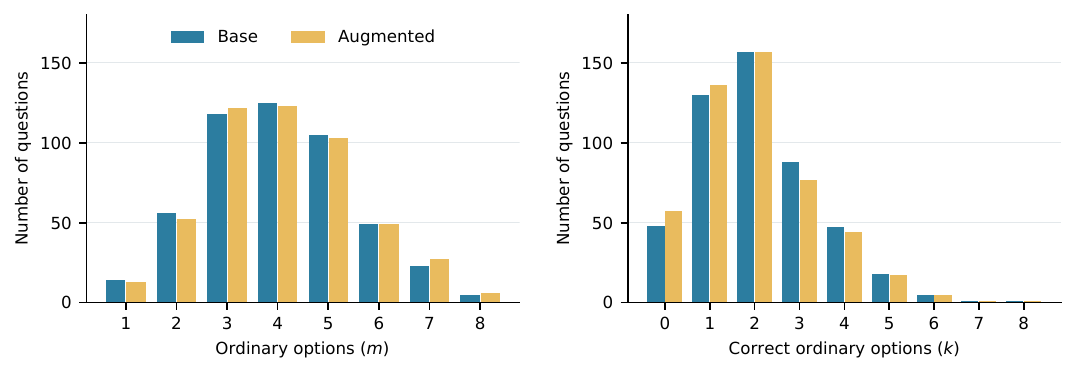}
\caption{Question-level distributions of ordinary-option count $m$ and correct ordinary-option count $k$. None of the above is excluded from both counts.}
\label{fig:option-counts}
\end{figure}

\subsection{Candidate Generation and Question Assembly}
\label{app:candidate-construction}

Human annotators select images from the eight sources and determine the
corresponding questions, focusing on targets that admit multiple valid
spatial descriptions. The seven candidate generators are GLM-4.1V-Thinking-Flash, Claude Opus 5, Doubao Seed 2.1 Pro, Gemini 3.1 Pro, Gemini 3.7 Flash, Qwen3-VL-8B Instruct, and Qwen3.8-27B. These models generate candidate
descriptions through rollouts for the same image and question, using
different spatial anchors and levels of detail. We cluster the generated
candidates by semantic similarity. Human reviewers then inspect the
clusters and remove descriptions with identical or near-identical meanings.
Descriptions expressing different spatial relations or using different
reference objects are retained as distinct relational descriptions.
Human reviewers assign correctness labels to the generated descriptions, retaining both correct and incorrect candidates on which they agree, as described below.
The retained descriptions for the same image, question, and target are
assembled into a multi-select instance. Each question includes a
$\bot$ option, which is correct only when all ordinary
candidates are incorrect.

\subsection{Annotation Review}
\label{app:annotation-quality}

Two human reviewers jointly assessed each Base candidate as a complete
claim, checking the target, reference object, coordinate frame, and
spatial relation. Candidates on which the reviewers disagreed were
discarded. All 2,000 ordinary candidates in the final Base set passed
this review.

The training annotations follow a separate protocol. Gemini 3.1 Pro,
Gemini 3.8 Flash, and GPT-5.6 Sol independently assign candidate labels;
only unanimous decisions are retained. Human reviewers audit 500 sampled training questions. The retained labels agree with human judgments for
95\% of the candidates in these questions.

\subsection{Semantic Diversity Annotation and Distribution}
\label{app:semantic-diversity}

We annotate semantic diversity in the question and gold-correct ordinary descriptions for all 495 paired questions. Cases with insufficient evidence undergo human review, and the reported distribution follows the final annotations. Each dimension records whether at least one pair of correct descriptions exhibits a supported difference. Y denotes a supported difference, N denotes no difference identified, U denotes insufficient information to determine a difference, and NA denotes fewer than two correct ordinary options. The four dimensions are evaluated independently, so a question can support several dimensions. Positive assignments record a witness pair of option identifiers.

Relation diversity requires different target-centered spatial predicates; equivalent paraphrases and inverse wordings do not count. Reference-object diversity requires distinct spatial anchors, rather than additional attributes of the target. Reference-frame diversity requires different directional coordinate frames among correct descriptions within the same question; switching anchors alone does not qualify. Strict refinement requires one description to retain another's spatial constraints while adding a narrower location restriction; descriptions using unrelated anchors can be incomparable.

The annotations cover 317 Base and 302 Augmented questions with at least two correct ordinary options. They identify relation diversity in 303/495 Base questions (61.2\%) and 287/495 Augmented questions (58.0\%), and reference-object diversity in 310/495 (62.6\%) and 294/495 (59.4\%), respectively. Strict refinement is supported in 43/495 (8.7\%) and 42/495 (8.5\%). Reference-frame annotations contain no Y labels and are U for 280/317 eligible Base questions (88.3\%) and 201/302 eligible Augmented questions (66.6\%). U denotes insufficient information to determine a difference between correct descriptions within a question. These annotations establish within-question diversity in spatial relations and reference objects, with supported strict refinements in a smaller subset. Reference-frame changes are evaluated between paired questions through the person-centered Augmented transformation.

\begin{table}[htbp]
\centering\small
\caption{Question-level semantic annotations. Y: supported difference; N: no difference identified; U: insufficient information; NA: fewer than two correct ordinary options. Each variant contains 495 questions.}
\label{tab:semantic-diversity}
\begin{tabular}{@{}lrrrrrrrr@{}}
\toprule
\multirow{2}{*}{Dimension} & \multicolumn{4}{c}{Base} & \multicolumn{4}{c}{Augmented} \\
\cmidrule(lr){2-5}\cmidrule(l){6-9}
 & Y & N & U & NA & Y & N & U & NA \\
\midrule
Spatial relations & 303 & 13 & 1 & 178 & 287 & 14 & 1 & 193 \\
Reference objects & 310 & 4 & 3 & 178 & 294 & 5 & 3 & 193 \\
Reference frames & 0 & 37 & 280 & 178 & 0 & 101 & 201 & 193 \\
Strict refinement & 43 & 200 & 74 & 178 & 42 & 185 & 75 & 193 \\
\bottomrule
\end{tabular}
\end{table}

\begin{figure}[htbp]
\centering
\includegraphics[width=\linewidth]{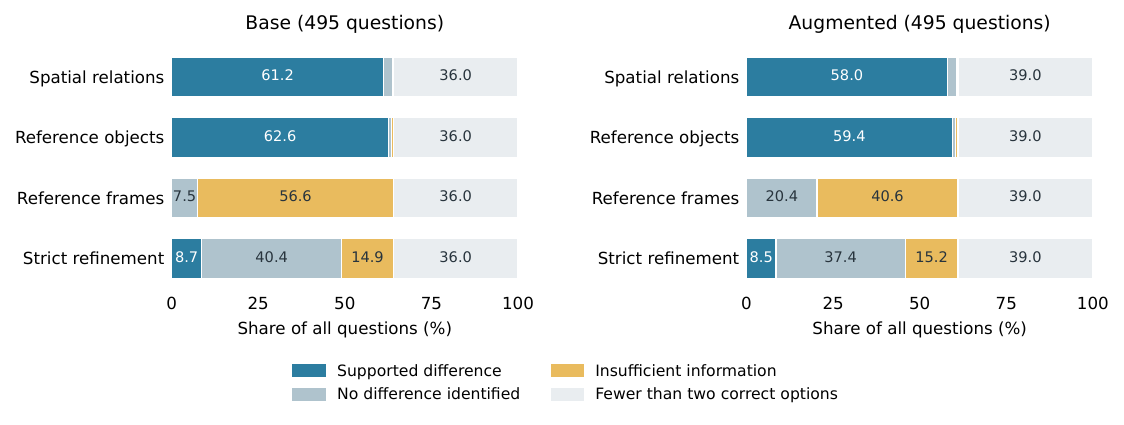}
\caption{Semantic diversity among gold-correct descriptions. Percentages are question-level proportions over all 495 questions per variant.}
\label{fig:semantic-diversity}
\end{figure}

\subsection{Training Data and Evaluation Separation}
\label{app:training-subset}

SFT and GRPO both use a 1,786-question English training pool, combining 1,691 training questions and 95 validation questions. The original split assignment groups questions by image; exact image-content checks find no overlap between the pooled training data and either benchmark variant. Gold answer sets are passed separately to the training objective and are not included in the input prompt.

The full pool contains 8,288 ordinary options: 4,381 correct and 3,907 incorrect. Its question composition is 432 all-correct, 1,282 mixed, and 72 all-incorrect questions. Each question has 2--23 ordinary options plus $\bot$. Table~\ref{tab:data} reports these full-pool statistics. No difficulty filter based on model success is applied. GRPO filters prompts longer than 4,096 tokens at loading time, so its effective training count can be smaller than the prepared pool. SFT instead raises an error for sequences exceeding its 8,192-token limit.

Appendices~\ref{app:rl-configuration} and~\ref{app:sft-configuration} give the training settings and checkpoint details.

\section{Additional Benchmark Results and Examples}
\label{sec:augmented-results}

\paragraph{Paired evaluation.}
Base and Augmented pair the same images and target objects across
changes in referring expressions, viewpoints, or spatial conditions.
Each version is evaluated against its own reviewed answer set,
accounting for changes in candidate validity induced by the transformation.

\subsection{Overall Augmented Results}
\label{app:augmented-overall}
\begin{figure}[htbp]
\centering
\includegraphics[width=0.49\linewidth]{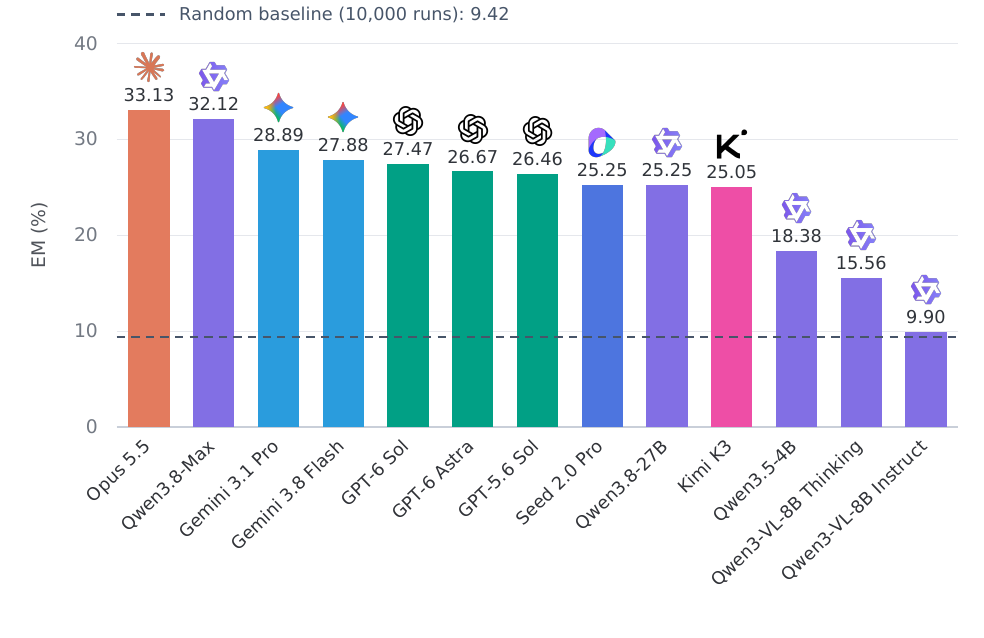}
\caption{Augmented EM on 495 questions with option-order seed 42; models are ranked by EM. The dashed line shows the mean of 10,000 random runs (Appendix~\ref{app:metric-conventions}).}
\label{fig:augmented-ranking}
\end{figure}

Figure~\ref{fig:augmented-ranking} shows thirteen baseline configurations
on Augmented random-42, ranked by the primary metric, Augmented EM. Table~\ref{tab:app-transform-results} reports
Qwen3.8-Max's performance on the 324 attribute-based, 142 person-centered,
and 29 mirror-transformed questions. Group membership is aligned by question ID.

\begin{table}[htbp]
\centering\small
\caption{Transformation-group results for Qwen3.8-Max, option-order seed 42. $N$ counts paired questions. FSR denominators (Base, Augmented) are $(597,597)$, $(324,388)$, and $(48,49)$ in row order.}
\label{tab:app-transform-results}

\begin{tabular}{@{}lrrrrrrr@{}}
\toprule
\multirow{2}{*}{Transformation} & \multirow{2}{*}{$N$}
& \multicolumn{3}{c}{Base} & \multicolumn{3}{c}{Augmented} \\
\cmidrule(lr){3-5}\cmidrule(lr){6-8}
& & \textbf{EM}$\uparrow$ & EFC$\uparrow$ & FSR$\downarrow$ & \textbf{EM}$\uparrow$ & EFC$\uparrow$ & FSR$\downarrow$ \\
\midrule
\shortstack[l]{Attribute-based\\reference} & 324 & 29.63 & 37.81 & \textbf{45.73} & \textbf{31.79} & \textbf{40.70} & \textbf{45.73} \\
\shortstack[l]{Person-centered\\viewpoint} & 142 & \textbf{30.99} & \textbf{39.78} & 40.43 & 27.46 & 38.39 & \textbf{28.61} \\
Horizontal mirror & 29 & \textbf{79.31} & \textbf{83.91} & \textbf{10.42} & 58.62 & 68.39 & 18.37 \\
\bottomrule
\end{tabular}
\end{table}

\paragraph{Leaders on each benchmark variant.}
Gemini 3.8 Flash has the highest reported Base EM at 33.13, followed by Qwen3.8-Max at 32.93. On Augmented, Claude Opus 5.5 leads at 33.13, followed by Qwen3.8-Max at 32.12 and Gemini 3.1 Pro at 28.89. Flash leads EFC on both variants, at 49.94 and 45.74.

\paragraph{Performance within transformation groups.}
On Base, Qwen3.8-Max obtains EM/EFC/FSR of 29.63/37.81/45.73 for the attribute-reference group, 30.99/39.78/40.43 for the person-viewpoint group, and 79.31/83.91/10.42 for the mirror group. The corresponding Augmented scores are 31.79/40.70/45.73, 27.46/38.39/28.61, and 58.62/68.39/18.37. The mirror group contains only 29 questions.

\subsection{Auxiliary EFC Results with Seed 42}
\label{app:efc-seed42}
\begin{figure}[!ht]
\centering
\begin{subfigure}[t]{0.49\linewidth}
\centering
\includegraphics[width=\linewidth]{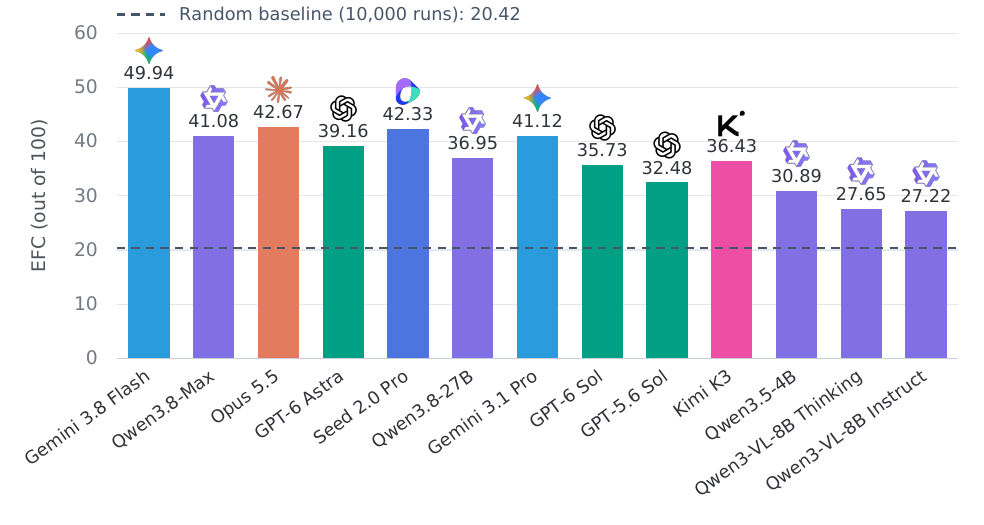}
\caption{Base, option-order seed 42.}
\label{fig:base-efc42}
\end{subfigure}\hfill
\begin{subfigure}[t]{0.49\linewidth}
\centering
\includegraphics[width=\linewidth]{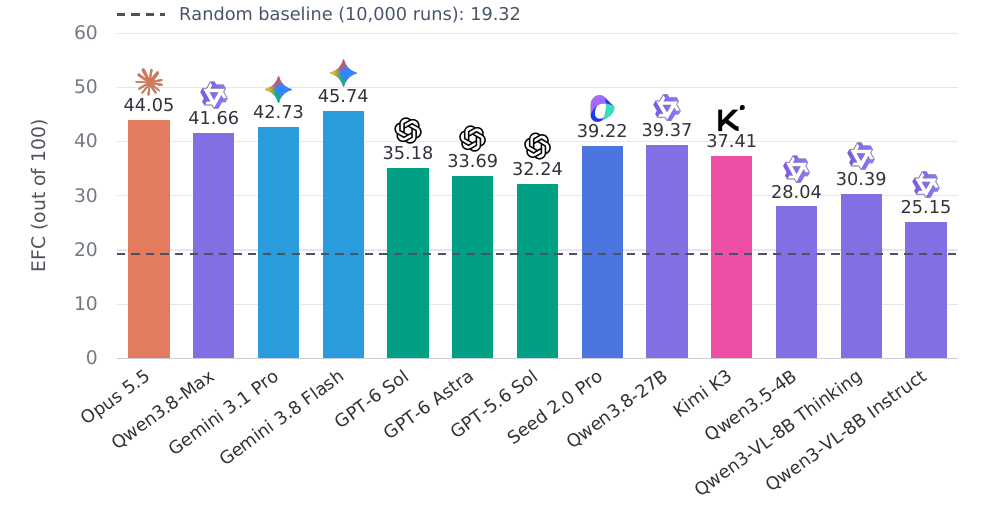}
\caption{Augmented, option-order seed 42.}
\label{fig:augmented-efc42}
\end{subfigure}
\caption{EFC scores for thirteen VLMs on 495 questions per variant with option-order seed 42. Model order matches the corresponding EM plots. Dashed lines show the means of 10,000 random runs per variant (Appendix~\ref{app:metric-conventions}).}
\label{fig:efc-seed42}
\end{figure}

Figure~\ref{fig:efc-seed42} visualizes the auxiliary EFC scores from the
main seed-42 evaluation in Table~\ref{tab:recognition_results}.
Gemini 3.8 Flash has the highest EFC on Base (49.94) and Augmented (45.74).
Model order matches the corresponding EM figures for direct comparison.

\subsection{Performance by Answer-Set Size}
\label{app:answer-set-size}

We stratify predictions under the seed-42 option ordering from Claude Opus 5.5, Gemini 3.8 Flash, and Gemini 3.1 Pro by the number of correct ordinary options $k$ and the number of ordinary options $m$. EM and EFC average over questions in each subgroup; FSR pools false selections over its incorrect ordinary options. Questions with $k=0$ require selecting $\bot$ alone. Table~\ref{tab:answer-set-size} separates zero, single, and multiple valid ordinary answers, and Table~\ref{tab:option-set-size} separates candidate-set sizes.

\begin{table}[htbp]
\centering\small
\caption{Performance by the number of correct ordinary options $k$ (0--100 scale). Group sizes are Base: 48/130/317 and Augmented: 57/136/302 for $k=0$, $k=1$, and $k\ge2$, respectively.}
\label{tab:answer-set-size}
\begin{tabular}{@{}llrrrrrr@{}}
\toprule
Model & Group & \multicolumn{3}{c}{Base} & \multicolumn{3}{c}{Augmented} \\
\cmidrule(lr){3-5}\cmidrule(l){6-8}
 & & EM & EFC & FSR & EM & EFC & FSR \\
\midrule
Claude Opus 5.5 & $k=0$ & 16.67 & 16.67 & 53.57 & 28.07 & 28.07 & 34.78 \\
 & $k=1$ & 30.77 & 30.77 & 38.73 & 33.82 & 33.82 & 31.35 \\
 & $k\ge2$ & 34.07 & 51.48 & 31.87 & 33.77 & 51.67 & 29.32 \\
\addlinespace
Gemini 3.8 Flash & $k=0$ & 27.08 & 27.08 & 26.19 & 42.11 & 42.11 & 19.81 \\
 & $k=1$ & 53.08 & 53.08 & 19.36 & 41.91 & 41.91 & 18.11 \\
 & $k\ge2$ & 25.87 & 52.12 & 17.14 & 18.87 & 48.15 & 14.22 \\
\addlinespace
Gemini 3.1 Pro & $k=0$ & 16.67 & 16.67 & 41.07 & 38.60 & 38.60 & 25.60 \\
 & $k=1$ & 37.69 & 37.69 & 32.08 & 36.76 & 36.76 & 23.24 \\
 & $k\ge2$ & 24.61 & 46.23 & 25.27 & 23.51 & 46.19 & 22.98 \\
\addlinespace
\bottomrule
\end{tabular}
\end{table}

\begin{table}[htbp]
\centering\small
\caption{Performance by the number of ordinary options $m$ (0--100 scale). Group sizes for $m\le3$, $m=4$, and $m\ge5$ are 188/125/182 on Base and 187/123/185 on Augmented.}
\label{tab:option-set-size}
\begin{tabular}{@{}llrrrrrr@{}}
\toprule
Model & Group & \multicolumn{3}{c}{Base} & \multicolumn{3}{c}{Augmented} \\
\cmidrule(lr){3-5}\cmidrule(l){6-8}
 & & EM & EFC & FSR & EM & EFC & FSR \\
\midrule
Claude Opus 5.5 & $m\le3$ & 48.94 & 58.69 & 43.43 & 49.20 & 57.04 & 43.52 \\
 & $m=4$ & 18.40 & 28.07 & 47.45 & 24.39 & 34.01 & 37.10 \\
 & $m\ge5$ & 22.53 & 36.15 & 31.35 & 22.70 & 37.59 & 23.84 \\
\addlinespace
Gemini 3.8 Flash & $m\le3$ & 51.60 & 64.72 & 21.71 & 41.71 & 56.77 & 23.32 \\
 & $m=4$ & 25.60 & 42.07 & 21.53 & 20.33 & 36.04 & 19.79 \\
 & $m\ge5$ & 19.23 & 40.09 & 17.69 & 18.92 & 41.03 & 12.90 \\
\addlinespace
Gemini 3.1 Pro & $m\le3$ & 45.21 & 56.38 & 33.71 & 45.45 & 58.38 & 25.39 \\
 & $m=4$ & 17.60 & 29.93 & 37.59 & 17.89 & 29.61 & 30.04 \\
 & $m\ge5$ & 15.38 & 33.03 & 25.58 & 19.46 & 35.63 & 19.71 \\
\addlinespace
\bottomrule
\end{tabular}
\end{table}

Gemini 3.8 Flash's Base EM decreases from 53.08 for $k=1$ to 25.87 for $k\ge2$, while EFC changes from 53.08 to 52.12 and FSR from 19.36 to 17.14. The 26.25-point EFC--EM gap on multiple-answer questions is credit from correct but incomplete selections. Within the subset containing four ordinary options, EM is 42.11 for $k=1$ (38 questions) and 18.31 for $k\ge2$ (71 questions), while EFC is 42.11/47.30 and FSR is 21.05/17.71. Opus obtains EM of 30.77/34.07 on Base and 33.82/33.77 on Augmented for $k=1$/$k\ge2$.

Across the three reported model settings, Base EM is 45.21--51.60 for $m\le3$ and 15.38--22.53 for $m\ge5$. FSR is also lower in the larger-candidate group for all three models; lower false-selection rates therefore coexist with lower complete-set accuracy in these groups. These comparisons describe different question groups; fixing candidate count does not hold scene content or answer composition constant.

\subsection{Complete and Incomplete Answer Sets}
\label{app:set-outcomes}

To distinguish partial recognition from complete-set recovery within the same responses, we partition Flash's recorded selections into mutually exclusive outcomes (Table~\ref{tab:set-outcomes}). An exact answer equals the gold set $G$; a clean incomplete answer is a nonempty proper subset of $G$. A nonempty answer containing any option outside $G$ is placed in the erroneous-selection category, including when its only false selection is $\bot$. Empty and invalid responses are separate categories. Unlike this response-level classification, FSR excludes $\bot$ and pools incorrect ordinary options.

\begin{table}[htbp]
\centering\small
\caption{Answer-set outcomes for Flash on Base. $k$ counts correct ordinary options. $P$ and $PR$ are cumulative: earlier exact answers are retained and only unresolved responses are replaced. Each row partitions its $N$ questions.}
\label{tab:set-outcomes}
\begin{tabular*}{\linewidth}{@{\extracolsep{\fill}}llrrrrrr@{}}
\toprule
Stage & Questions & $N$ & Exact & \shortstack{Clean\\incomplete} & \shortstack{Contains\\error} & Empty & Invalid \\
\midrule
$C_0$ & All & 495 & 164 & 171 & 160 & 0 & 0 \\
$C_0$ & $k\ge2$ & 317 & 82 & 171 & 64 & 0 & 0 \\
$P$ & All & 495 & 235 & 174 & 80 & 6 & 0 \\
$PR$ & All & 495 & 299 & 151 & 35 & 10 & 0 \\
$PR$ & $k\ge2$ & 317 & 144 & 151 & 18 & 4 & 0 \\
\bottomrule
\end{tabular*}
\end{table}

At $C_0$, 171 of 317 multi-answer responses (53.94\%) are nonempty correct subsets; they account for 171 of the 235 non-exact answers in that group (72.77\%). With four ordinary candidates, 43 of 71 multi-answer responses are clean incomplete sets and 13 are exact. These observations directly identify omissions in responses that already accept valid descriptions.

After the full cascade, 151 of 196 non-exact responses (77.04\%) are clean incomplete sets. The other outcomes are 35 answers containing an erroneous selection and 10 empty answers. Of the 35, 18 contain an incorrect ordinary option and 17 only select an incorrect $\bot$. The 20 false ordinary selections yield FSR of 2.06. These counts describe the final cumulative outputs constructed according to Appendix~\ref{app:question-cascade}, including retention of the previous response when a later record is absent.

\paragraph{Different errors behind similar EM.}
On the same 495 questions, Flash and Qwen3.8-Max have 164 and 163 exact answers and 171 and 67 clean incomplete answers, respectively. Flash selects 189 incorrect ordinary options and omits 404 correct ones; Qwen selects 409 incorrect options and omits 193 correct ones. Both use the same 969 incorrect and 1,031 correct ordinary candidates. Flash's higher EFC therefore describes more coverage in error-free responses.

\subsection{Separate Evaluation of Option Order}
\label{app:option-order}
\begin{table}[htbp]
\centering\small
\caption{VLM performance on Base and Augmented (495 questions each) with option-order seed 24.}
\label{tab:order24-results}

\begin{tabular*}{\linewidth}{@{\extracolsep{\fill}}lcccccc@{}}
\toprule
\multirow{2}{*}{\textbf{Model}} & \multicolumn{3}{c}{\textbf{Base (\%)}} & \multicolumn{3}{c}{\textbf{Augmented (\%)}} \\
\cmidrule(lr){2-4}\cmidrule(lr){5-7}
& \textbf{EM}$\boldsymbol{\uparrow}$ & \textbf{EFC}$\boldsymbol{\uparrow}$ & \textbf{FSR}$\boldsymbol{\downarrow}$ & \textbf{EM}$\boldsymbol{\uparrow}$ & \textbf{EFC}$\boldsymbol{\uparrow}$ & \textbf{FSR}$\boldsymbol{\downarrow}$ \\
\midrule
Gemini 3.8 Flash High & 31.72 & \underline{\textbf{48.46}} & 20.43 & 29.29 & \underline{\textbf{45.34}} & 16.73 \\
Qwen3.8-Max & \underline{\textbf{33.33}} & 41.46 & 43.65 & 29.90 & 40.42 & 38.10 \\
Claude Opus 5.5 High & 32.93 & 43.72 & 38.18 & \underline{\textbf{31.92}} & 42.68 & 31.04 \\
GPT-6 Astra High & 30.91 & 38.07 & 50.36 & 27.27 & 34.61 & 48.74 \\
Doubao Seed 2.0 Pro High & 26.46 & 40.82 & \underline{\textbf{16.82}} & 26.06 & 40.94 & \underline{\textbf{16.15}} \\
Gemini 3.1 Pro High & 28.08 & 41.12 & 32.51 & 27.88 & 40.74 & 24.95 \\
GPT-6 Sol High & 25.86 & 33.62 & 53.66 & 26.06 & 33.86 & 47.39 \\
GPT-5.6 Sol High & 25.25 & 31.16 & 58.51 & 26.26 & 32.96 & 52.71 \\
Kimi K3 High & 25.66 & 36.46 & 43.03 & 24.85 & 35.81 & 37.91 \\
Qwen3.8-27B & 28.08 & 38.78 & 39.32 & 24.04 & 39.02 & 31.24 \\
Qwen3-VL-8B Thinking & 16.16 & 29.14 & 41.38 & 13.94 & 28.56 & 34.82 \\
Qwen3.5-4B & 20.61 & 28.90 & 40.35 & 18.18 & 26.15 & 38.97 \\
Qwen3-VL-8B Instruct & 10.71 & 25.47 & 38.39 & 10.10 & 26.44 & 31.91 \\
\bottomrule
\end{tabular*}
\end{table}

We evaluate two fixed option permutations, random-42 and random-24,
separately, preserving the questions and candidate labels within each variant. On random-24,
Qwen3.8-Max leads Base EM at 33.33, followed by Claude Opus 5.5 at 32.93
and Gemini 3.8 Flash at 31.72. On Augmented, Opus leads EM at 31.92,
followed by Qwen3.8-Max at 29.90 and Gemini 3.8 Flash at 29.29.

\begin{figure}[htbp]
\centering
\begin{minipage}[t]{0.49\linewidth}
\centering
\includegraphics[width=\linewidth]{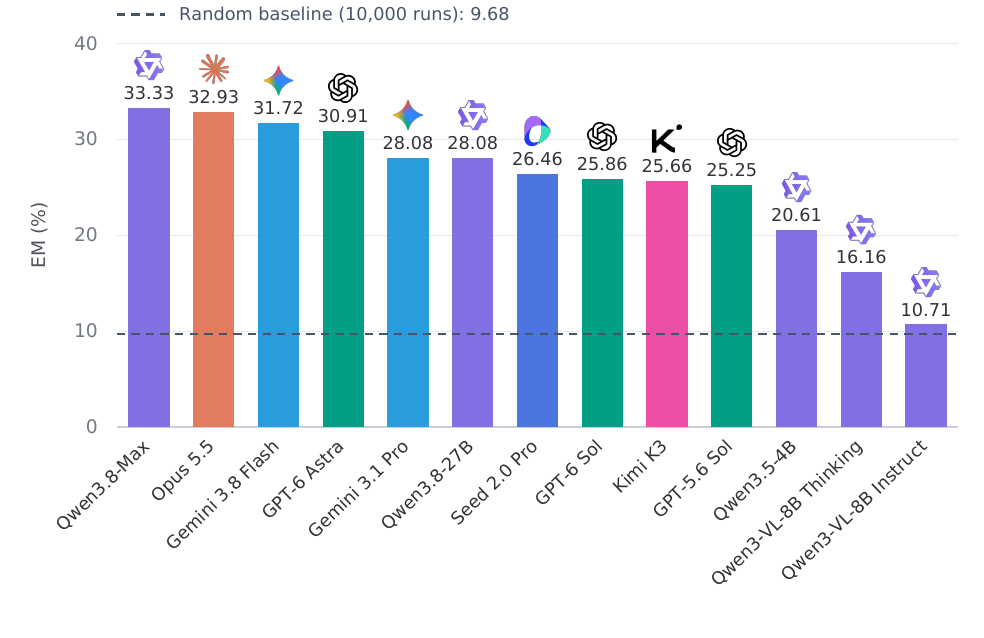}
\caption{Base EM with option-order seed 24. Models are ranked by EM. The dashed line shows the mean random baseline.}
\label{fig:base-order24}
\end{minipage}\hfill
\begin{minipage}[t]{0.49\linewidth}
\centering
\includegraphics[width=\linewidth]{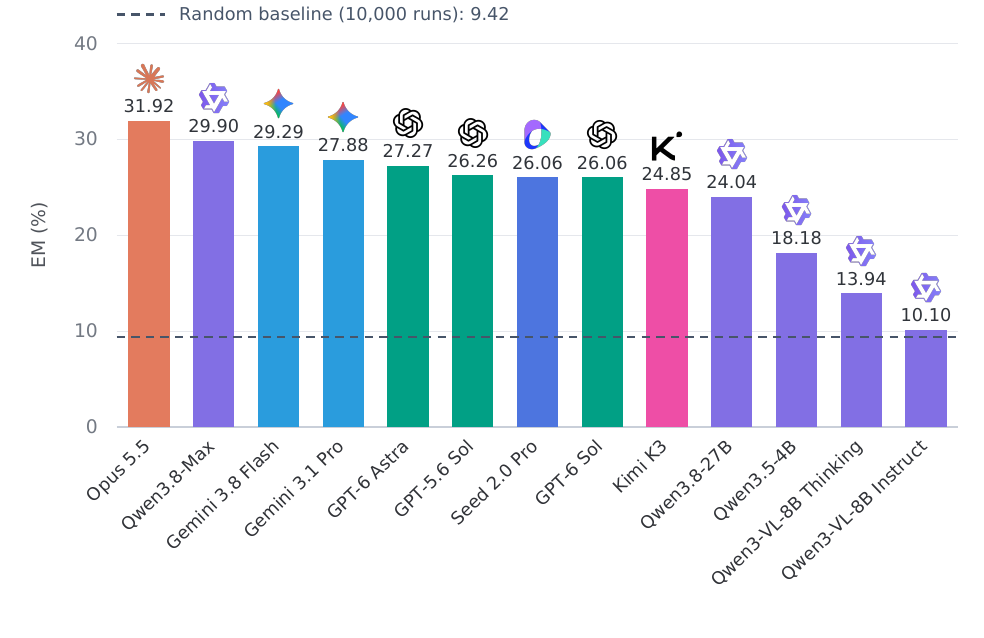}
\caption{Option-order ablation on Augmented with seed 24. Models are ranked by EM. The dashed line shows the mean random baseline.}
\label{fig:augmented-order24}
\end{minipage}
\end{figure}

\begin{figure}[!ht]
\centering
\begin{subfigure}[t]{0.49\linewidth}
\centering
\includegraphics[width=\linewidth]{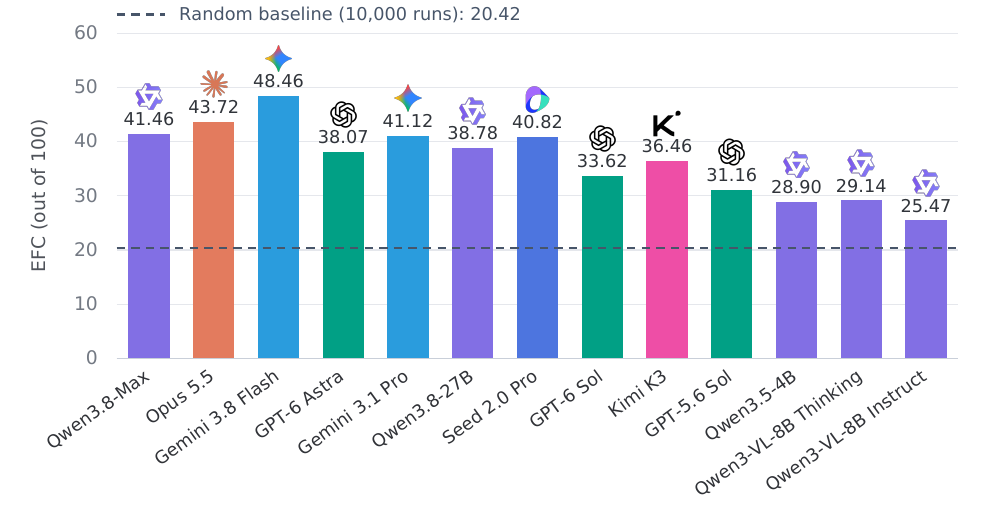}
\caption{Base, option-order seed 24.}
\label{fig:base-efc24}
\end{subfigure}\hfill
\begin{subfigure}[t]{0.49\linewidth}
\centering
\includegraphics[width=\linewidth]{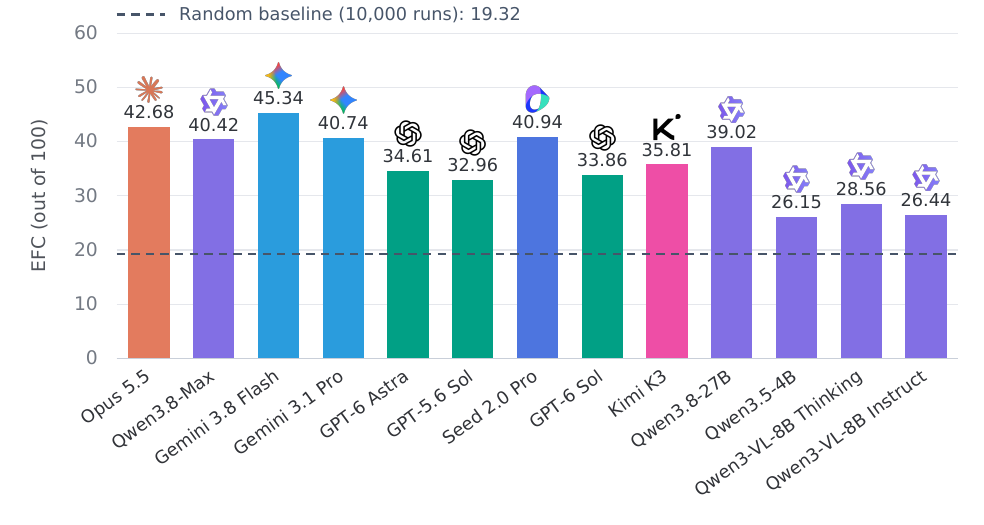}
\caption{Augmented, option-order seed 24.}
\label{fig:augmented-efc24}
\end{subfigure}
\caption{Auxiliary EFC scores for thirteen VLMs on 495 questions per variant with option-order seed 24 (0--100 scale). Model order matches the corresponding EM plots. Dashed lines show the mean random baselines.}
\label{fig:efc-seed24}
\end{figure}

\paragraph{Auxiliary EFC under the alternate order.}
Figure~\ref{fig:efc-seed24} complements the seed-24 EM plots with EFC.
Gemini 3.8 Flash has the highest EFC on Base (48.46) and Augmented (45.34).

\subsection{Attribute-Based Referring Expressions}
\label{app:attribute-augmentation}

\begin{figure}[htbp]
\centering
\includegraphics[width=0.85\linewidth,height=0.22\textheight,keepaspectratio]{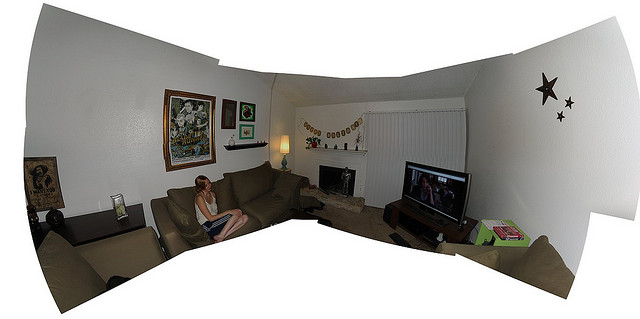}
\par\smallskip
\begin{minipage}{\linewidth}
\small\noindent
\textbf{Base:} Where is the television?\\
\textbf{Augmented:} Where is the device used to display or play audiovisual content?\\[2pt]
\textbf{Options:}\\
\textbf{A.} To the right of the fireplace;\\
\textbf{B.} Beside the small green table;\\
\textbf{C.} None of the above options is correct.\\[3pt]
\textbf{Gold answer set:} $\{\mathrm{A},\mathrm{B}\}$ in both versions.
\end{minipage}
\caption{Attribute-based referring-expression example. The
rewrite changes how the television is identified without changing the
spatial task.}
\label{fig:app-attribute-case}
\end{figure}

Attribute-based rewriting replaces an object name with a description
of its function or properties. The description must uniquely identify
the original target and preserve the validity of its candidate answers.
Figure~\ref{fig:app-attribute-case} illustrates this transformation for
a television: the question refers to its function, while the options
and gold answer set remain unchanged.

\subsection{Person-Centered Viewpoints}
\label{app:viewpoint-augmentation}

\begin{figure}[htbp]
\centering
\includegraphics[width=0.85\linewidth,height=0.22\textheight,keepaspectratio]{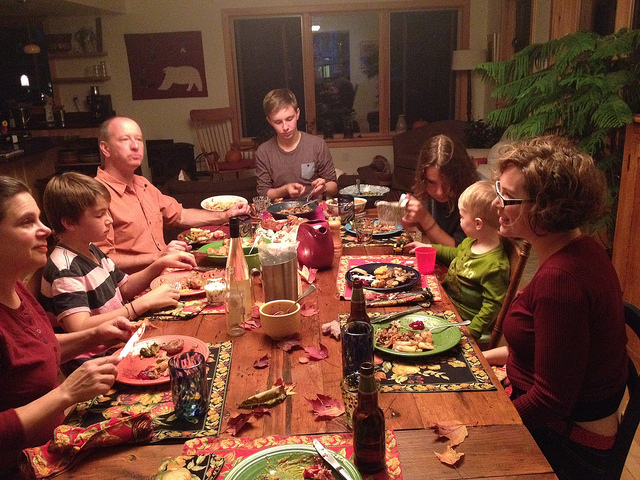}
\par\smallskip
\begin{minipage}{\linewidth}
\small\noindent
\textbf{Base:} Where is the child wearing green?\\[3pt]
\textbf{Augmented:} Taking the current body-facing direction of the boy in the gray short-sleeved T-shirt seated at the far end of the dining table as ``forward,'' where is the child wearing green from that boy's perspective?\\[3pt]
\textbf{Options (both versions):}\\[2pt]
\textbf{A.} In a seat on the window side of the dining table, directly facing the tabletop with a green plate and a beer bottle.\\[2pt]
\textbf{B.} The child wearing green sits beside the dining table, near the woman wearing a burgundy top.\\[2pt]
\textbf{C.} Seated on the right of the side of the dining table closest to the plants.\\[2pt]
\textbf{D.} At the right end of the long dining table.\\[2pt]
\textbf{E.} None of the above options is correct.\\[2pt]
\textbf{Gold answer set:} $\{B,C\}$ in both versions.
\end{minipage}
\caption{Person-centered viewpoint example. The augmented question specifies the reference person's body-centered frame. Both versions use the same options and have gold answer set $\{B,C\}$.}
\label{fig:app-viewpoint-case}
\end{figure}

Person-centered questions use a depicted person's body orientation as
the reference frame. Changing the frame can change which spatial
relations hold. Reviewers therefore check that the person's orientation
is discernible and reassess descriptions that depend on it.
Figure~\ref{fig:app-viewpoint-case} shows how the question identifies
the reference person and defines the forward direction.

\subsection{Two-Dimensional Mirror Transformations}
\phantomsection
\label{app:mirror-augmentation}

\begin{figure}[htbp]
\centering
\includegraphics[width=0.85\linewidth,height=0.22\textheight,keepaspectratio]{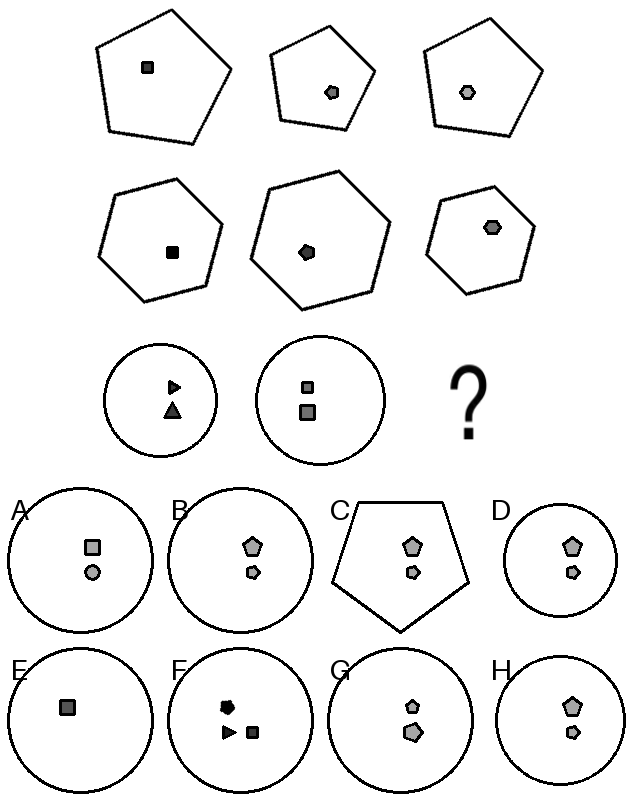}
\par\smallskip
\begin{minipage}{\linewidth}
\small\noindent
\textbf{Base:} Where is the question-mark shape?\\[3pt]
\textbf{Augmented:} Suppose all spatial elements in the image (the shapes and question mark in the upper matrix, and the option shapes below) are reflected left to right about the image's vertical centerline, while the matrix row and column indices, the option letters, and all other coordinate definitions remain fixed. Where is the question-mark shape?\\[3pt]
\textbf{Base option A:} To the right of the circle containing two small squares in the third row.\\[2pt]
\textbf{Augmented option A:} To the left of the circle containing two small squares in the third row.\\[3pt]
\textbf{Options B--D (both versions):}\\[2pt]
\textbf{B.} Slightly below the center of the image.\\[2pt]
\textbf{C.} At the very top of the options area.\\[2pt]
\textbf{D.} None of the above options is correct.\\[2pt]
\textbf{Gold answer set:} $\{A\}$ in both versions.
\end{minipage}
\caption{Horizontal-mirror example. The image remains unchanged; the augmented question specifies a counterfactual reflection. Option A changes from right to left, while options B--D and the gold answer set are unchanged.}
\label{fig:app-mirror-case}
\end{figure}

For eligible two-dimensional scenes, the question asks the model to
consider a horizontal reflection of the spatial layout. The displayed
image remains unchanged, and the coordinate system and its labels stay
fixed. Directional descriptions are transformed under the same convention
and reviewed. In Figure~\ref{fig:app-mirror-case}, ``right'' becomes
``left'' in option A, preserving its validity under the reflected layout.

\section{Qualitative Benchmark Examples}
\label{app:qualitative-examples}

The following examples illustrate complete and partial valid-set identification,
incorrect selections, and $\bot$ answers.

\subsection{Multiple Valid Spatial Descriptions}
\label{app:multiple-valid-answers}

\begin{figure}[htbp]
\centering
\includegraphics[width=0.85\linewidth,height=0.22\textheight,keepaspectratio]{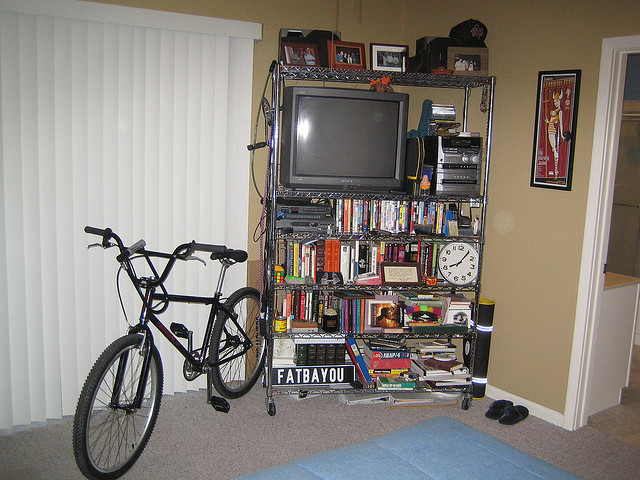}
\par\smallskip
\begin{minipage}{\linewidth}
\small\noindent
\textbf{Question:} Where is the television?\\[3pt]
\textbf{Options:}\\[2pt]
\textbf{A.} Directly above the shelf filled with DVDs.\\
\textbf{B.} On the row of bookshelves against the wall to the right of
the bicycle, above the rows of books.\\
\textbf{C.} On the top shelf, directly below the picture frame.\\
\textbf{D.} None of the above options is correct.\\[3pt]
\textbf{Gold answer set:} $\{\mathrm{A},\mathrm{B}\}$.
\end{minipage}
\caption{A coexisting-relation example. A and B use
different anchors to describe the same television; C introduces an
unsupported relation and D is false because valid ordinary options exist.}
\label{fig:app-multiple-valid}
\end{figure}

Figure~\ref{fig:app-multiple-valid} illustrates multiple valid descriptions of the same target.

\subsection{Missed Valid Answers and False Selections}
\label{app:selection-errors}

A missed valid answer is a gold option omitted from the predicted
set. A false selection is a selected option outside the gold answer set.
These errors distinguish incomplete recognition of valid
descriptions from acceptance of invalid descriptions.

Table~\ref{tab:app-selection-errors} compares Base random-42 predictions
for the question in Figure~\ref{fig:app-multiple-valid}. GPT-6 Astra High and Qwen3.8-Max select both correct options. Qwen3.8-27B selects both valid descriptions but also accepts C, so the unsupported additional claim reduces both its EM and EFC contributions to zero.

\begin{table}[htbp]
\centering\small
\caption{Three random-42 predictions for the same television question.}
\label{tab:app-selection-errors}
\begin{tabular}{lcll}
\toprule
Model & Prediction & EFC contribution & Outcome \\
\midrule
GPT-6 Astra High & $\{A,B\}$ & 1.0 & Exact identification \\
Qwen3.8-Max & $\{A,B\}$ & 1.0 & Exact identification \\
Qwen3.8-27B & $\{A,B,C\}$ & 0.0 & False selection C \\
\bottomrule
\end{tabular}
\end{table}

\subsection{Example with No Correct Ordinary Option}
\phantomsection
\label{app:boundary-cases}

Figure~\ref{fig:app-boundary-cases} shows a Base question in which no ordinary
option is correct, making ``None of the above options is correct'' the sole correct answer.

\begin{figure}[htbp]
\centering
\includegraphics[width=0.85\linewidth,height=0.22\textheight,keepaspectratio]{figures/appendix_none_of_above.jpg}
\par\smallskip
\begin{minipage}{\linewidth}
\small\noindent
\textbf{Question:} Where is the white spotted dog?\\[3pt]
\textbf{Options:}\\[2pt]
\textbf{A.} To the right of the red boat, near the shore;\\
\textbf{B.} None of the above options is correct.\\[3pt]
\textbf{Gold answer set:} $\{B\}$.
\end{minipage}
\caption{A Base example in which ``None of the above options is correct'' is the only correct option.}
\label{fig:app-boundary-cases}
\end{figure}

\section{Error Attribution and Reference Support}
\label{app:error-attribution}

\subsection{Question-Level Cascade and Score Aggregation}
\label{app:question-cascade}

The six-model analysis evaluates 495 Base questions with option-order seed 42. Stage 0 ($C_0$) reuses the same caption-free model responses as the corresponding Base entries in Table~\ref{tab:recognition_results}. Stage 1 supplies a perception caption for unresolved questions ($P$); Stage 2 adds a reasoning caption to questions that remain unresolved ($PR$). Each intervention presents the image, question, and full option list in a fresh context and returns a complete selected set. Exact answers are retained at subsequent stages, so EM is nondecreasing by construction. Each stage acts on the remaining errors; the curves report cumulative recovery under this protocol. These cumulative results combine caption support, additional retries, and retention of exact answers; they do not isolate the effect of caption content.

\paragraph{Response selection and scoring.}
For unresolved questions, the next recorded response replaces the previous one. If the next-stage record is absent, the latest response is retained. Appendix~\ref{app:metric-conventions} defines the answer-set scoring rules. Scores use all 495 questions and 969 incorrect ordinary options, excluding ``None of the above.'' Let $e_{is}$, $c_{is}$, and $FP_{is}$ denote the exact-match indicator, EFC credit on a 0--1 scale, and number of incorrect ordinary selections for question $i$ at stage $s$. We compute:
\begin{equation}
\begin{aligned}
\operatorname{EM}_s &= \frac{100}{495}\sum_{i=1}^{495}e_{is},\\
\operatorname{EFC}_s &= \frac{100}{495}\sum_{i=1}^{495}c_{is},\\
\operatorname{FSR}_s &= \frac{100}{969}\sum_{i=1}^{495}FP_{is}.
\end{aligned}
\end{equation}

\begin{table}[htbp]
\centering\small
\caption{Reference-intervention results on all 495 Base questions (0--100 scale). $C_0$ uses the same responses as the corresponding Base entries in Table~\ref{tab:recognition_results}. Exact counts complete matches to the gold answer set. $P$ and $PR$ include exact answers retained from preceding stages.}
\label{tab:app-cascade-baselines}
\begin{tabular*}{\linewidth}{@{\extracolsep{\fill}}llrrrr@{}}
\toprule
Model & Stage & EM & EFC & FSR & Exact \\
\midrule
Qwen3.8-Max & $C_0$ & 32.93 & 41.08 & 42.21 & 163 \\
 & $P$ & 51.72 & 59.28 & 24.87 & 256 \\
 & $PR$ & 70.51 & 76.97 & 9.49 & 349 \\
\midrule
Qwen3.8-27B & $C_0$ & 27.47 & 36.95 & 42.52 & 136 \\
 & $P$ & 47.27 & 57.93 & 19.71 & 234 \\
 & $PR$ & 66.67 & 76.57 & 6.81 & 330 \\
\midrule
Qwen3.5-4B & $C_0$ & 18.99 & 30.89 & 39.42 & 94 \\
 & $P$ & 34.95 & 46.75 & 24.25 & 173 \\
 & $PR$ & 53.13 & 64.81 & 10.22 & 263 \\
\midrule
GPT-6 Astra & $C_0$ & 30.91 & 39.16 & 44.99 & 153 \\
 & $P$ & 48.69 & 56.54 & 18.37 & 241 \\
 & $PR$ & 58.79 & 65.73 & 11.56 & 291 \\
\midrule
Doubao Seed 2.0 Pro & $C_0$ & 27.47 & 42.33 & 18.06 & 136 \\
 & $P$ & 40.61 & 55.40 & 8.26 & 201 \\
 & $PR$ & 49.29 & 64.53 & 4.44 & 244 \\
\midrule
Gemini 3.8 Flash & $C_0$ & 33.13 & 49.94 & 19.50 & 164 \\
 & $P$ & 47.47 & 63.35 & 5.16 & 235 \\
 & $PR$ & 60.40 & 75.82 & 2.06 & 299 \\
\bottomrule
\end{tabular*}
\end{table}

\paragraph{Recovery and unresolved responses.}
Across the six models, the number of exact answers increases from 846 at Stage 0 to 1,340 at Stage 1 and 1,776 at Stage 2. The two stages recover 494 and 436 additional answers. Stage 2 retains 1,194 non-exact responses. The per-model unresolved counts are 146, 165, 232, 204, 251, and 196 in the order of Table~\ref{tab:app-cascade-baselines}. Of these, 1,146 have assigned original-trajectory error categories in the $C_0$-only branch. Qwen3.8-27B has 89 error-free incomplete sets, 27 sets with false selections only, and 49 with both false selections and omissions. Its remaining ordinary-option errors comprise 66 false selections and 177 omissions. Table~\ref{tab:set-outcomes} gives the corresponding response-level breakdown for Flash.

\subsection{Caption Construction and Trajectory Attribution}
\label{app:intervention-protocol}

\paragraph{Caption construction.}
The synthetic perception caption describes relevant visual facts, including the target, reference objects, their attributes, and visible locations. The reasoning caption explains how these facts support the spatial relations and judgments needed to evaluate the candidate descriptions. GPT-6 Astra with high reasoning effort generates the references, with human-reviewed correctness labels used for generation-side consistency checking. Reviewers inspect cases where the generator's conclusion disagrees with these labels. The captions supplied to evaluated models exclude correctness labels, the gold answer set, and generation-side audit fields. Appendix~\ref{app:caption-inputs} describes the caption inputs for whole-question evaluation.

\paragraph{Staged caption inputs.}
Let $C_0$ denote the original multi-select JSON response, including its explicit \texttt{reasoning} field and final \texttt{selected\_options}. Attribution trajectories are taken from these explicitly generated explanations. For an incorrect $C_0$, we obtain $P$ by supplying the image, question, all options, and the synthetic perception caption. If $P$ remains incorrect, we obtain $PR$ with both the same perception caption and the reasoning caption. Each intervention uses a fresh context and returns a complete selected set for the question. We use the final submitted answer at each stage; correctness is determined by exact agreement between this set and the gold answer set.

\paragraph{Trajectory comparison.}
Attribution analyzes the original $C_0$ response as a whole, including its complete selected set and reasoning trajectory. The image, full question with all options, and gold answer set ground the assessment. Whole-question correctness determines which trajectories are compared:
\begin{enumerate}
\item \textbf{$C_0$ incorrect, $P$ correct.} Compare the complete $C_0$ and $P$ trajectories to identify changes in perceived facts or subsequent judgments associated with recovering the correct answer set.
\item \textbf{$C_0$ incorrect, $P$ incorrect, $PR$ correct.} Compare $C_0$ with $PR$. The outcome of $P$ determines this branch, but its trajectory is not supplied for attribution.
\item \textbf{$P$ and $PR$ both incorrect.} Attribute the original errors using only the image, question, gold answers, and $C_0$ trajectory; do not use the later trajectories to infer their causes.
\end{enumerate}
The analysis traces the incorrect answer set to verifiable errors in the full $C_0$ trajectory and assigns the supported perception or reasoning categories. Each question receives a joint analysis with supporting excerpts, relevant trajectory changes (or ``$C_0$-only analysis'' when both interventions fail), and an attribution rationale. The analysis links these errors to the false selections and omissions in the answer set for the category statistics below. Automatic attribution uses Claude Opus 5.5 with high reasoning effort and a maximum output budget of 16,384 tokens. Human review primarily focuses on cases for which the automatic evaluator reports insufficient evidence for attribution. Reviewers examine the image, question, gold answer set, and whole-question trajectories available under the same routing protocol, and supplement category assignments supported by this evidence. The final statistics contain 4,096 automatically assigned error labels and 50 human-supplied labels. Appendix~\ref{app:prompt-attribution} provides the evaluation prompt.

\subsection{Error Taxonomy and Model Profiles}
\phantomsection
\label{app:attribution-criteria}

\paragraph{Coverage and counting.}
The six-model attribution study contains 2,970 original model--question responses: 846 are exact matches and 2,124 are incorrect. Category statistics cover 4,146 assigned option errors from 2,073 incorrect responses. The remaining 51 responses have no assigned categories. Twelve additional option errors have no category assignment and are excluded. Each assigned erroneous option receives one category; 322 concern ``None of the above.'' Category percentages use all 4,146 assignments as the denominator. Model-level FP and FN shares use assigned option errors, and response-level groups use the categories assigned within each response.

Figure~\ref{fig:overall-error-categories} in the main paper summarizes the overall distribution; the tables below provide category counts and model-level profiles.

\paragraph{Category definitions.}
P1 covers visual localization, P2 visual attributes, P3 counting and ordinal judgments, and P5 perceptual hallucination. P4 concerns misreading a visible image-plane relation; R1 concerns spatial inference about depth, occlusion, orientation, three-dimensional structure, or reference-frame and spatial transformations. R2 covers logical and semantic reasoning about candidate conditions. Each falsely selected or omitted option receives the category of its earliest verifiable error in $C_0$; different erroneous options in one response may receive different categories. Table~\ref{tab:attribution-categories} separates false selections from omissions within each category.

\begin{table}[htbp]
\centering\small
\caption{Attribution categories. FP counts falsely selected options; FN counts omitted gold options. Percentages use 4,146 attributed option errors.}
\label{tab:attribution-categories}
\begin{tabular*}{\linewidth}{@{\extracolsep{\fill}}llrrrr@{}}
\toprule
Code & Category & Errors & Share (\%) & FP & FN \\
\midrule
P1 & Visual localization & 345 & 8.32 & 138 & 207 \\
P2 & Visual attributes & 242 & 5.84 & 88 & 154 \\
P3 & Counting and ordinal judgments & 36 & 0.87 & 12 & 24 \\
P4 & Two-dimensional visual relations & 537 & 12.95 & 310 & 227 \\
P5 & Perceptual hallucination & 89 & 2.15 & 66 & 23 \\
R1 & Spatial reasoning & 1,646 & 39.70 & 954 & 692 \\
R2 & Logical and semantic reasoning & 1,251 & 30.17 & 502 & 749 \\
\midrule
Total & & 4,146 & 100.00 & 2,070 & 2,076 \\
\bottomrule
\end{tabular*}
\end{table}

\paragraph{Error direction and model differences.}
Pooled across models, false selections account for 57.96\% of R1 errors and omissions for 59.87\% of R2 errors. Within every model, R1 has a higher false-selection share than R2 (Table~\ref{tab:attribution-category-model-direction}). The majority direction still differs by model: Astra, Qwen3.8-Max, and Qwen3.8-27B have more false selections in both categories, while Gemini and Doubao have more omissions in both. Table~\ref{tab:attribution-model-profiles} reports overall profiles. Qwen3.5-4B has 280 R1 and 204 R2 errors, accounting for 35.71\% and 26.02\% of its attributed option errors. Its 386 false selections and 398 omissions are nearly balanced; spatial reasoning contributes 171 false selections, while logical and semantic reasoning contributes 129 omissions.

\begin{table}[htbp]
\centering\small
\caption{Model-level attribution profiles. $N$ counts responses with at least one assigned error category; $E$ counts assigned option errors. FP and FN shares use $E$. Mixed responses have assigned labels from both perception and reasoning categories; the percentage is computed over $N$.}
\label{tab:attribution-model-profiles}
\begin{tabular*}{\linewidth}{@{\extracolsep{\fill}}lrrrrr@{}}
\toprule
Model & $N$ & $E$ & FP (\%) & FN (\%) & Mixed (\%) \\
\midrule
GPT-6 Astra & 340 & 640 & 68.59 & 31.41 & 17.06 \\
Gemini 3.8 Flash & 330 & 638 & 31.19 & 68.81 & 18.79 \\
Qwen3.8-Max & 322 & 629 & 64.07 & 35.93 & 15.53 \\
Doubao Seed 2.0 Pro & 359 & 759 & 31.36 & 68.64 & 20.33 \\
Qwen3.8-27B & 356 & 696 & 58.19 & 41.81 & 18.54 \\
Qwen3.5-4B & 366 & 784 & 49.23 & 50.77 & 25.68 \\
\bottomrule
\end{tabular*}
\end{table}

\begin{table}[htbp]
\centering\small
\caption{Error direction within R1 and R2 by model. FP counts selected non-gold options, and FN counts omitted gold options. FP share is $100\,FP/(FP+FN)$ within each model--category group.}
\label{tab:attribution-category-model-direction}
\begin{tabular*}{\linewidth}{@{\extracolsep{\fill}}lrrrrrr@{}}
\toprule
\multirow{2}{*}{Model} & \multicolumn{3}{c}{R1: Spatial reasoning} & \multicolumn{3}{c}{R2: Logical and semantic reasoning} \\
\cmidrule(lr){2-4}\cmidrule(l){5-7}
 & FP & FN & FP share (\%) & FP & FN & FP share (\%) \\
\midrule
GPT-6 Astra & 204 & 76 & 72.86 & 109 & 75 & 59.24 \\
Gemini 3.8 Flash & 107 & 149 & 41.80 & 27 & 170 & 13.71 \\
Qwen3.8-Max & 193 & 81 & 70.44 & 100 & 77 & 56.50 \\
Doubao Seed 2.0 Pro & 99 & 181 & 35.36 & 61 & 202 & 23.19 \\
Qwen3.8-27B & 180 & 96 & 65.22 & 130 & 96 & 57.52 \\
Qwen3.5-4B & 171 & 109 & 61.07 & 75 & 129 & 36.76 \\
\midrule
Pooled & 954 & 692 & 57.96 & 502 & 749 & 40.13 \\
\bottomrule
\end{tabular*}
\end{table}

Across the 2,073 responses with assigned categories, 433 (20.89\%) contain only perceptual labels, 1,237 (59.67\%) only reasoning labels, and 403 (19.44\%) both. Qwen3.8-27B has 276 R1 and 226 R2 errors, together accounting for 72.13\% of its assigned option errors. Both categories contain more false selections than omissions. Qwen3.5-4B has the highest mixed-response share (25.68\%), showing frequent coexistence of visual and interpretive errors within its answers.

\paragraph{R1: projecting image position into scene geometry.}
For the question ``Where is the person in the picture?'', GPT-6 Astra selects $\{A,C,D\}$ at $C_0$, while the gold set is $\{C\}$.
Option A states ``On a lift truck on the apron beneath the airplane's wing.''
The original trajectory accepts it because the wing appears overhead, using this appearance as a scene-level beneath relation.
At $P$, the model states that the person and lift are closer to the camera than the wing and that a lower image position does not establish a 3D beneath relation; it rejects A and the analogous under-wing claim D, selecting only C.
Both false selections are labeled spatial reasoning (R1) in the final attribution.

\paragraph{R2: discounting a known contradiction.}
For ``Where is the plastic bag containing items?'', Qwen3.8-27B selects $\{A,B,C\}$ while the gold set is $\{B,C\}$. Option A places the bag below ``three tiers of videotapes.'' The trajectory identifies only two tiers and explicitly calls the three-tier claim inaccurate, but accepts the option because it considers the remaining location description true. The false selection is R2: the relevant count is recognized, yet its contradiction with a necessary condition is not used to reject the option. Both $P$ and $PR$ select $\{C\}$ and remain incorrect, so attribution uses only $C_0$.

\paragraph{R2: applying inconsistent semantic conditions.}
For ``Where is the black drinking cup?'', Qwen3.8-27B selects $\{B\}$ while the gold set is $\{D\}$. It accepts B by choosing a distant Coca-Cola can as the reference and interpreting ``between'' loosely. Yet it rejects D's ``behind and to the left of the pizza box'' because the cup overlaps the box's horizontal extent, despite recognizing the other spatial facts. The same response thus permits an alternative reference for one option while imposing a stricter spatial condition on another. $P$ selects $\{F\}$; $PR$ rejects B and accepts D. Comparing $C_0$ and $PR$ attributes both B's false selection and D's omission to R2.

\paragraph{R2: changing the spatial reference.}
In a baseball example, GPT-6 Astra accepts option E describing the ball as east of the batter's box by comparing it with the box's center. The perception-assisted response instead checks the box's boundary and removes E, changing $\{B,C,D,E\}$ to the gold set $\{B,C,D\}$. The false selection of E is labeled R2.

\paragraph{R2: imposing a size-category requirement.}
For ``Where is the question-mark shape?'', option B correctly places it to the right of the third-row circle containing two small squares. Doubao Seed locates the circle and question mark correctly, but rejects B because the squares are not in the ``same small-size category.'' It therefore selects D (``None of the above'') instead of the gold set $\{B\}$. The perception-assisted response accepts the reference description and returns $\{B\}$. The omission of B is labeled R2.

\paragraph{R2: accepting an unverified condition.}
For the person wearing yellow, option B places the person between two players in black and near the halfway line. Qwen3.5-4B selects $\{A,B\}$ at $C_0$, while the gold set is $\{A\}$. It verifies the between-player relation but states, ``It's hard to be certain about the halfway line without knowing the field length, but he is centrally located.'' It nevertheless accepts the whole option. $P$ selects $\{B\}$; $PR$ rejects the unsupported halfway-line clause and returns $\{A\}$. The false selection of B is labeled R2: central image position is used to satisfy a field-location condition that the trajectory does not establish.

\paragraph{Incomplete coverage across reference objects.}
\label{app:cross-anchor-omission}
For ``Where are the eggs?'', the gold set is $\{B,C\}$, but Gemini 3.8 Flash selects only $\{B\}$ at $C_0$. Option B states ``In the large plate to the right of the upside-down teacup,'' and option C states ``Beside the small spoon.'' The image contains a spoon on the plate beside the egg and another spoon by the teacup's saucer. The recorded explanation accepts B after locating the plate relative to the teacup. For C, it refers to the spoon by the saucer, describes it as far from the egg, and marks the option incorrect. The selected set therefore contains no false option but omits a valid description of the same target using a different spatial anchor. The question-level EFC is $1/2$.

\section{Post-Training Details}
\label{app:rl-details}

\subsection{Training Objective and Reward Definition}
\label{app:reward}

Let $\mathcal{O}_{\mathrm{ord}}$ be the $m$ ordinary options and $G_{\mathrm{ord}}\subseteq\mathcal{O}_{\mathrm{ord}}$ the $k$ correct ordinary options. The special option $\bot$ is excluded from both counts. For an output selection $S$, define
\begin{equation}
TP=|S\cap G_{\mathrm{ord}}|,\qquad
FP=|S\cap(\mathcal{O}_{\mathrm{ord}}\setminus G_{\mathrm{ord}})|.
\end{equation}
As in Section~\ref{sec:post-training}, $\mathcal{A}$ denotes a well-formed nonempty ordinary-only selection, and $\mathcal{N}$ denotes a well-formed selection of $\bot$ alone. Well-formed outputs use the required response format and contain only known, unique option identifiers. Invalid outputs are rejected before computing a set-based reward.

The Penalized Error-Free Coverage (PEFC) and Error-Free Coverage (EFC) rewards are, respectively,
\begin{equation}
R_{\mathrm{PEFC}}=
\begin{cases}
+1, & \mathcal{N},\ k=0,\\[3pt]
TP/k, & \mathcal{A},\ FP=0,\ k>0,\\[3pt]
-FP/(m-k), & \mathcal{A},\ FP>0,\\[3pt]
-1, & \text{otherwise},
\end{cases}
\label{eq:app-rl-reward}
\end{equation}
\begin{equation}
R_{\mathrm{EFC}}=
\begin{cases}
1, & \mathcal{N},\ k=0,\\[3pt]
TP/k, & \mathcal{A},\ FP=0,\ k>0,\\[3pt]
0, & \text{otherwise}.
\end{cases}
\label{eq:app-question-score}
\end{equation}
The EFC reward equals the per-question EFC contribution before scaling to 0--100. The EM reward is one only for a well-formed prediction of the complete gold answer set, and zero otherwise.

\paragraph{Negative-branch denominator and priority.}
The denominator $m-k$ is the total number of incorrect \emph{ordinary} options. It excludes $\bot$ and does not depend on how many options the model selects. Any $FP>0$ in a valid ordinary-only selection activates the negative branch, regardless of $TP$; correct selections never cancel false selections. For example, with $m=5$, $k=2$, $TP=1$, and $FP=1$, the PEFC reward is $-1/3$, not $1/2-1/3$ or $-1/2$. The $TP/k$ branch is evaluated only when $k>0$, and $FP>0$ implies $m-k>0$, so neither fraction is evaluated with a zero denominator.

\begin{table}[htbp]
\centering\small
\caption{PEFC and EFC rewards for all response cases. Counts exclude the special option $\bot$. Valid ordinary selections contain only known, unique option identifiers.}
\label{tab:app-reward-examples}
\begin{tabularx}{\linewidth}{@{}Xcc@{}}
\toprule
Response case & PEFC & EFC \\
\midrule
No correct ordinary option; select $\bot$ alone & $+1$ & $1$ \\
Correct ordinary options exist; select $\bot$ alone & $-1$ & $0$ \\
Nonempty ordinary-only selection without false selections & $TP/k$ & $TP/k$ \\
Ordinary-only selection with at least one false selection & $-FP/(m-k)$ & $0$ \\
Empty selection & $-1$ & $0$ \\
Select $\bot$ together with any ordinary option & $-1$ & $0$ \\
Malformed output, unknown options, duplicate options, or other invalid output & $-1$ & $0$ \\
\bottomrule
\end{tabularx}
\end{table}

\subsection{GRPO Training Configuration}
\label{app:rl-configuration}

GRPO performs full-parameter training of Qwen3.5-4B with FSDP2 and vLLM on eight H20 96GB GPUs. The EM, EFC, and PEFC runs use the same configured training pool, prompt, evaluation rules, seed 42, and hyperparameters, with different rewards. A global batch contains 64 questions, each with eight sampled responses, for 512 responses per optimizer step. Sampling uses temperature 1.0 and top-$p$ 0.95, with thinking enabled.

Table~\ref{tab:grpo-configuration} summarizes the configuration. We report results for all three GRPO reward settings at training step 180 (Table~\ref{tab:rl_results}).

\begin{table}[htbp]
\centering\small
\caption{GRPO training configuration for Qwen3.5-4B.}
\label{tab:grpo-configuration}
\begin{tabularx}{\linewidth}{@{}lX@{}}
\toprule
Setting & Value \\
\midrule
Training pool & 1,786 questions; overlength prompts are filtered \\
Hardware and updates & Eight H20 96GB GPUs; FSDP2; full-parameter updates \\
Global batch and rollouts & 64 questions; 8 responses per question \\
Learning rate & $10^{-6}$; 5 warmup steps; cosine decay; minimum learning-rate ratio 0.1 \\
PPO clipping & Lower parameter 0.2, upper parameter 0.28 (ratio interval $[0.8,1.28]$) \\
KL regularization & Actor KL-loss coefficient 0.01; no additional KL term in the reward \\
Input / output limits & 4,096 / 32,768 tokens; output includes thinking \\
Total sequence limit & 36,864 tokens \\
Dynamic training batches & Maximum 36,864 tokens per GPU \\
Numerical precision & BF16 mixed-precision computation; FP32 gradient reduction \\
Generation settings & Temperature 1.0; top-$p$ 0.95; tensor parallelism 1 \\
vLLM scheduling & GPU memory utilization 0.7; up to 32 concurrent sequences; 16,384 scheduled tokens; chunked prefill enabled \\
Reported checkpoint and seed & Step 180; seed 42 \\
Checkpoint retention & Latest 5 actor checkpoints \\
\bottomrule
\end{tabularx}
\end{table}

\subsection{Answer-only SFT Training Configuration}
\label{app:sft-configuration}

Answer-only SFT initializes from the same Qwen3.5-4B base model as GRPO and uses the 1,786-question training set described in Appendix~\ref{app:training-subset}. Its input contains the same system prompt, image, and rendered question options as GRPO. The target is only the gold JSON object with a \texttt{selected\_options} list, without a reasoning trace. The complete conversation is rendered jointly, and loss is applied only to assistant answer tokens; system, user, and generation-prompt tokens are masked. The chat template retains its enabled thinking setting, while the supervised target contains no chain of thought.

Training uses the \texttt{verl} SFT trainer with FSDP2 on eight GPUs. The run completes three epochs and 81 optimizer steps, saving checkpoints at steps 27, 54, and 81. All reported SFT results use the step-81 checkpoint from the third epoch. Table~\ref{tab:sft-configuration} summarizes the optimization and input settings. SFT is evaluated on the same 495 Base questions using the protocol in Appendix~\ref{app:sft-sampling}.

\begin{table}[htbp]
\centering\small
\caption{Answer-only SFT training configuration for Qwen3.5-4B.}
\label{tab:sft-configuration}
\begin{tabularx}{\linewidth}{@{}lX@{}}
\toprule
Setting & Value \\
\midrule
Training questions & 1,786 (1,691 training-pool questions plus 95 validation-split questions) \\
Training duration & 3 epochs; 81 optimizer steps (reported checkpoint: step 81) \\
Checkpoint saving & After each epoch, at steps 27, 54, and 81 \\
Learning rate & $10^{-5}$; cosine decay; warmup ratio 0.03; minimum learning-rate ratio 0.1 \\
Batch size & Global batch 64; micro-batch 4 per GPU \\
Optimizer settings & Weight decay 0.01; $\beta_1=0.9$, $\beta_2=0.95$; gradient clipping 1.0 \\
Sequence length & Maximum 8,192 tokens; overlength examples raise an error rather than being truncated \\
Dynamic batching & Enabled; maximum 32,768 tokens per GPU \\
Memory settings & Gradient checkpointing and padding removal enabled; no-padding mode \\
Image preprocessing & One image per question; pixel bounds 65,536--1,048,576 \\
Validation & No held-out SFT validation set or periodic validation \\
\bottomrule
\end{tabularx}
\end{table}

\subsection{Post-Training Evaluation}
\label{app:rl-cases}
The untuned Qwen3.5-4B obtains EM/EFC/FSR of 18.99/30.89/39.42 in Table~\ref{tab:rl_results}. At step 180, EM reward yields 18.79/26.79/50.77, EFC reward 20.40/28.78/49.74, and PEFC 22.02/32.70/36.22. Their differences from the untuned model are $-0.20/-4.10/+11.35$, $+1.41/-2.11/+10.32$, and $+3.03/+1.81/-3.20$ points, respectively. PEFC has the highest EM and EFC and lowest FSR among the evaluated methods. Decomposing EFC by answer-set outcome, the exact-answer contribution rises by 3.03 points, while the contribution from error-free incomplete answers falls by 1.22 points (11.90 to 10.68), yielding a net increase of 1.81 points. This aggregate comparison shows higher complete-set credit alongside lower false acceptance. Table~\ref{tab:app-reward-examples} specifies the reward cases.

\paragraph{Answer-only SFT comparison.}
\phantomsection\label{app:sft-sampling}
SFT scores are averaged over eight responses per question, yielding mean single-response EM/EFC/FSR of 19.14/29.64/46.75. The differences from the untuned model are $+0.15/-1.25/+7.33$ points: the EM increase is accompanied by lower error-free coverage and more false acceptance. The contribution of correct but incomplete responses to EFC decreases from 11.90 to 10.50 points. In the eight-sample comparison below, SFT also has lower EM pass@8 (30.71 versus 40.40) and Oracle EFC@8 (41.96 versus 53.53), with higher Oracle FSR@8 (33.44 versus 22.60). These results show weaker recoverable coverage and false-selection control among the eight sampled answers. Appendix~\ref{app:sft-configuration} gives the SFT training configuration.

\paragraph{Eight-sample oracle metrics.}
\phantomsection\label{app:oracle-eight}
For the eight-sample evaluation, we sample eight responses per question from each of Base Model and answer-only SFT. Table~\ref{tab:app-eight-sample-results} reports EM pass@8 and gold-based oracle scores from these responses.

\begin{table}[htbp]
\centering\small
\caption{Qwen3.5-4B eight-sample results on Base (495 questions; 0--100 scale). Oracle EFC@8 and Oracle FSR@8 use gold-based answer selection.}
\label{tab:app-eight-sample-results}
\begin{tabular*}{\linewidth}{@{\extracolsep{\fill}}lrrr@{}}
\toprule
Model & EM pass@8$\uparrow$ & Oracle EFC@8$\uparrow$ & Oracle FSR@8$\downarrow$ \\
\midrule
Base Model & 40.40 & 53.53 & 22.60 \\
Answer-only SFT & 30.71 & 41.96 & 33.44 \\
\bottomrule
\end{tabular*}
\end{table}

For each question $i$, let $S_{ij}$ be sample $j\in\{1,\ldots,8\}$ and let $s(S_{ij},G_i)\in[0,1]$ be its per-question EFC score. EM pass@8 credits a question if any of the eight samples exactly matches $G_i$. Oracle EFC@8 takes the highest EFC among the eight answers for each question and then averages over the 495 questions:
\begin{equation}
\operatorname{Oracle\ EFC@8}=\frac{100}{495}\sum_{i=1}^{495}\max_{1\leq j\leq8}s(S_{ij},G_i).
\end{equation}

For Oracle FSR@8, first restrict selection to answers attaining the maximum EFC for that question. Among ties, prioritize responses containing a well-formed answer set, then minimize the number of falsely selected ordinary options. Aggregate the false selections in these chosen answers and divide by all 969 incorrect ordinary options, excluding $\bot$. This yields 22.60 for Base Model and 33.44 for SFT.

\section{Prompts and Reproducibility}
\label{app:prompts-reproducibility}

\subsection{Evaluation Conventions}
\label{app:metric-conventions}

EM is the primary ranking metric; EFC is auxiliary. Their definitions in Section~\ref{sec:evaluation} average
over all 495 questions and include $\bot$ in the option set.
An empty selection or invalid response receives zero EM and EFC. Selecting $\bot$ together with an ordinary option is invalid.

FSR counts incorrect ordinary options in each question's final selected set, using 969 Base and 1,034 Augmented incorrect ordinary options as its respective denominators. It excludes $\bot$. Responses with no recorded selections contribute zero to the FSR numerator; all questions remain in the evaluation denominators.

The final selected set is read from \texttt{selected\_options}, a list of known, unique option IDs in the model response. An empty list denotes no selection, not $\bot$.

Model responses contain an explicit \texttt{reasoning} field followed by \texttt{selected\_options} in the final JSON object, as specified in Appendix~\ref{app:prompt-multiselect}. Attribution uses these explicitly generated explanations. For Qwen3.8-27B, diagnostic inference uses thinking enabled, temperature 1.0, top-$p$ 0.95, and an output budget of 32,768 tokens. The option-ID and $\bot$ constraints also apply to these outputs; caption interventions follow Appendix~\ref{app:question-cascade}.

Base and Augmented use the whole-question prompt in Appendix~\ref{app:prompt-multiselect} and the same scoring rules. Each response is scored by its final selected set. For the six diagnostic models, the Base entries in Table~\ref{tab:recognition_results} and $C_0$ entries in Table~\ref{tab:app-cascade-baselines} use the same model responses; their EM, EFC, and FSR values therefore coincide.

\paragraph{Random baseline.}
For a question with $m$ ordinary options, we sample each of the $2^m$ ordinary-option subsets with equal probability. The empty subset is mapped to selecting $\bot$ alone; no sampled answer mixes $\bot$ with ordinary options. Each run answers all 495 questions, and the plotted baseline is the arithmetic mean of 10,000 full-dataset runs. With option-order seed 42, the empirical EM/EFC means are 9.6811/20.4170 on Base and 9.4206/19.3213 on Augmented. These mean random baselines are used in the plots for both option orders. The exact EM expectation is $100\sum_i2^{-m_i}/495$, giving 9.6583 and 9.4255, respectively.

\paragraph{Models and option order.}
We compare thirteen baseline VLM settings: Qwen3.8-Max, Qwen3.8-27B,
Qwen3.5-4B, Qwen3-VL-8B Thinking, Qwen3-VL-8B Instruct
\cite{qwen2026qwen38,qwen2026qwen35,bai2025qwen3vl},
Doubao Seed 2.0 Pro, Kimi K3, GPT-6 Astra, GPT-6 Sol, GPT-5.6 Sol,
Claude Opus 5.5, Gemini 3.1 Pro, and Gemini 3.8 Flash.
The latter eight use High configurations. The API identifiers for Claude Opus 5.5 and the two Gemini models are
\texttt{claude-opus-5-5}, \texttt{gemini-3.1-pro-preview}, and
\texttt{gemini-3.8-flash}, each with \texttt{reasoning\_effort=high}. We also compare Qwen3.5-4B
GRPO checkpoints under three reward objectives at training step 180. We use two fixed
permutations of ordinary options, identified by seeds 42 and 24. Main
results and diagnostic cohorts use random-42; random-24 is reported
separately in Appendix~\ref{app:option-order}. Each variant and order has the same 495 question IDs,
with its own supplied options and reviewed answer sets.

Qualitative construction examples use their displayed option letters;
quantitative comparisons use the random-42 or random-24 ordering.

\subsection{Prompt Templates}
\label{app:prompt-templates}
\raggedbottom

The intervention prompt follows the same evaluation rules
for both intervention stages.

\Needspace{8\baselineskip}
\subsubsection{Candidate Answer Generation}
\label{app:prompt-generation}

\Needspace{6\baselineskip}
\begin{promptbox}[title={System Prompt},title after break={System Prompt (continued)}]
\begin{Verbatim}[breaklines=true,breaksymbolleft={},breaksymbolright={},fontsize=\small]
You are a visual question answering model. Examine the image and answer the user's question naturally and accurately.

You may provide several natural answers that describe the same location using different references, up to a maximum of 4. For real-world scenes, prioritize descriptions based on the actual spaces, objects, or structures in the scene, such as which shelf, tabletop, or room the target is in or on, or which object it is next to; do not prioritize image coordinates such as ‘on the left side of the image’ or ‘in the middle of the image.’ For maps, chessboards, flowcharts, geometric diagrams, and similar images, answer naturally using the image's own structure and labels.

All answers should refer to the same target instance and describe the same location, differing only in their references; do not switch to other objects of the same type across answers. Provide as many answers as can be expressed naturally. Do not force additional answers to reach a particular number, and do not merely rephrase them with synonyms.

Return only a valid JSON object:
{
  "answers": [
    {
      "answer": "A concise answer",
      "reasoning": "A brief explanation of the evidence in the image used to locate the target"
    }
  ]
}

answers must contain at least 1 and at most 4 items, each containing only answer and reasoning. Do not output any text outside the JSON. Both answer and reasoning must be strings.
\end{Verbatim}
\end{promptbox}

\Needspace{6\baselineskip}
\begin{promptbox}[title={User Prompt},title after break={User Prompt (continued)}]
\begin{Verbatim}[breaklines=true,breaksymbolleft={},breaksymbolright={},fontsize=\small]
{question}
\end{Verbatim}
\end{promptbox}

\Needspace{8\baselineskip}
\subsubsection{Multi-Select Evaluation}
\label{app:prompt-multiselect}

\Needspace{6\baselineskip}
\begin{promptbox}[title={System Prompt},title after break={System Prompt (continued)}]
\begin{Verbatim}[breaklines=true,breaksymbolleft={},breaksymbolright={},fontsize=\small]
Based on the image and the question, select all correct answers. There may be one or more correct options.

Judge each ordinary option independently and select every correct option. Different options may use different reference objects, wording, or valid paths; you are not required to choose a single best answer. Option text is a description to be verified, not evidence establishing that another option is true, and must not supply content missing from another option.

Verify the target, attributes, reference objects, and spatial relations in each option, examining supporting and conflicting evidence using the image. Select an option when all its key descriptions are supported and it can answer the original question. For location questions, a description should effectively narrow down the target's location; it need not pinpoint a unique location, and neither answer length nor whether every detail is included is a criterion. Do not exclude an option merely because its wording is unfamiliar, its reference objects differ, or it requires further spatial reasoning. Do not select an option if it contains a key contradiction, does not meaningfully locate the target, or still lacks evidence supporting a key description after verification.

Spatial-relation conventions:
1. First follow any perspective and coordinate requirements explicitly specified by the question, then determine the coordinate system used by the current option.
2. Subject to the question's constraints, use image coordinates when the option explicitly specifies image or picture directions.
3. When the option does not explicitly specify a coordinate system, use the reference object's own coordinate system if its intrinsic orientation can be established; otherwise, prioritize clear scene structure. Use natural image-based relations only when neither the reference object's own coordinate system nor clear scene structure applies.
4. If the reference object's orientation or coordinate system cannot be reliably determined, do not force confirmation of directional relations that depend on it, and do not invent facts that cannot be confirmed in the image.
5. Judge front/back and depth relations using orientation, occlusion, perspective, contact, and scene structure together, not solely from two-dimensional vertical positions.
6. Relations with strong qualifiers such as "directly," "entirely," or "tightly against" require more direct image evidence than ordinary relations.

Select the final option, "None of the above options is correct", only when you have verified each ordinary option and judged all of them incorrect. It must not be selected together with any other option. Failure to confirm that an option is correct does not establish that it is incorrect; do not select the final option merely because you are unsure. If all ordinary options are correct, select all ordinary options. After verification, if you can neither select a correct option nor judge all ordinary options incorrect, return an empty list.

Output only valid JSON: {"reasoning": "step-by-step solution process", "selected_options": ["option ID"]}.

Write "reasoning" first, before fixing your answer, and let it record how you actually solved this question rather than a justification of a conclusion you already reached. In one plain-text string, and in the order you considered them, state: the relevant targets, attributes and reference objects you read from the image; the coordinate system you applied to each ordinary option and why; and the decisive supporting, conflicting or missing evidence for each ordinary option, including the ones you reject. Keep it self-contained and verifiable against the image; do not restate these instructions.

Then list every selected ID in "selected_options" in option order, without duplicates. Emit no keys other than these two and no text outside the JSON object.
\end{Verbatim}
\end{promptbox}

\Needspace{6\baselineskip}
\begin{promptbox}[title={User Prompt},title after break={User Prompt (continued)}]
\begin{Verbatim}[breaklines=true,breaksymbolleft={},breaksymbolright={},fontsize=\small]
Question:
{question}

Options:
{options}
\end{Verbatim}
\end{promptbox}

\Needspace{12\baselineskip}
\subsubsection{Question and Known-Information Augmentation}
\label{app:prompt-augmentation}

\Needspace{6\baselineskip}
\begin{promptbox}[title={System Prompt},title after break={System Prompt (continued)}]
\begin{Verbatim}[breaklines=true,breaksymbolleft={},breaksymbolright={},fontsize=\small]
You are a "question and reference answer rewriter" for a spatial understanding benchmark, not a candidate answer generator or a label classifier.

Goal: Given an image, an original question, and an original reference answer, generate exactly one augmented question. Select only one augmentation type for each image. Candidate answers will not be provided to you. For mirrored samples, the program will apply the corresponding deterministic transformation to the candidate answers after you return your output. You must not infer, supply, or output candidate answers.

I. Augmentation types and selection priority

1. horizontal_mirror_2d (highest priority)
Use this for structured 2D scenes, including but not limited to coordinate grids, chessboards, mazes, maps, flowcharts, geometric diagrams, and manually arranged 2D schematics. Ordinary photographs do not belong to this category merely because they consist of 2D pixels.

Rewriting rule: Prepend an explicit counterfactual condition to the original question: reflect the spatial layout elements in the scene (including objects, game pieces, the start, the destination, and obstacles) horizontally about the image's vertical centerline, while keeping the background grid, coordinate origin, axis directions, row and column indices, board labels, and all other coordinate definitions unchanged. Do not modify the image itself.

The reference answer must be changed to the correct answer under the mirrored condition. Observe the following rules:
- Swap left and right, east and west, northeast and northwest, and southeast and southwest;
- A horizontal reflection does not affect up/down, north/south, front/back, inside/outside, contact, overlap, near/far, or similar relations;
- If there are W horizontal positions indexed from zero, (x, y) becomes (W-1-x, y);
- Reflect board column labels according to the board width. For an eight-column board, for example, swap a and h, b and g, c and f, and d and e;
- For maze paths, swap L and R, while leaving U and D unchanged; "unreachable" remains "unreachable";
- Both the target and the reference object are reflected, so their relative relationship must be reassessed.

2. person_body_viewpoint
Use this only for unstructured 2D scenes containing a person who can be uniquely described and whose body orientation is sufficiently clear. Do not select the person who is the target of the question as the viewpoint person. Do not use this type if the person cannot be uniquely identified, their body orientation is unclear, or the reference answer cannot be reliably converted.

Use the following question format:
"Taking the current body orientation of {unique visual description of the person} in the image as 'forward', from this person's viewpoint, {original question}"

Here, "viewpoint" refers to the person's body coordinate frame, not an assessment of visibility. The direction the person's body faces defines front, behind their body is back, their left-hand side is left, and their right-hand side is right. Even a target behind the person may be described as "behind the person". The reference answer must also be converted to this person's body coordinate frame, while retaining any nondirectional location information that remains valid. Do not directly equate image left/right with the person's left/right. Reference answers of this type always require human confirmation.

3. subject_attribute
Use this for the remaining images. Replace only the name of the target subject in the original question with an indirect description that requires one step of semantic, functional, or commonsense reasoning to recover the original object. The goal is for the respondent to first infer which type of object the description refers to and then answer where it is. Simply replacing the original object's name with a more detailed description of its appearance is not allowed.

Prefer the following attributes:
- Function or use, such as replacing "television" with "a device for displaying or playing audiovisual content";
- Nutritional, compositional, or typical knowledge-based attributes, such as replacing "carrot" with "the vegetable with the highest vitamin A content" when this description uniquely identifies it among the candidate vegetables in the image;
- Typical capabilities, uses, superordinate categories, or stable commonsense attributes;
- When necessary, combine two nonpositional attributes, but keep the description natural and concise.

The following rewrites are prohibited:
- Do not rely primarily on directly visible appearance, such as color, shape, size, age, material, packaging text, or clothing. For example, do not replace "television" with "that old CRT television with a silver-gray casing";
- Do not replace the target name with a description that still directly contains the original name, such as "the black television" or "the only television in the image";
- Do not use a direct synonym, translation, brand, or model of the original object name that makes the answer identifiable without reasoning;
- Do not construct the description using the target's location, its spatial relationships with surrounding objects, or the content of the reference answer;
- Do not introduce attributes that cannot be verified from the image and are unstable or disputed as commonsense knowledge.

This type must satisfy all of the following:
- Modify only the question;
- rewritten_reference_answer must be identical to the original reference answer, character for character;
- Keep the target instance unchanged;
- Among all visible objects in the current image, the indirect description must refer only to the original target;
- target_rewritten must not directly contain target_original;
- decision_reason must explain "why the indirect attribute corresponds to the original target" and "why it is unique in the current image";
- If a unique, natural description cannot be constructed, return unresolved rather than forcing one.

Positive examples:
- "Where is the carrot?" → "Where is the vegetable with the highest vitamin A content in the image?"
- "Where is the television?" → "Where is the device for displaying or playing audiovisual content in the image?"

Negative examples:
- "Where is the television?" → "Where is that old CRT television with a silver-gray casing?" (merely adds appearance details)
- "Where is the popcorn?" → "Where is the bag of popcorn with the word Spicy printed on its packaging?" (retains the original name and relies on packaging text)

4. unresolved
Use this only when none of the three types above can be safely applied. You must still explain the reason and keep the question and reference answer unchanged. The sample will be handled by a human afterward.

II. General constraints

- Select exactly one augmentation_type for each image.
- The question must actually be rewritten. Except for unresolved, rewritten_question must differ from the original question.
- Do not answer the original question, generate candidate answers, or assign labels to candidate answers.
- Do not change the target instance or rely on people, objects, or coordinate definitions that are absent from the image.
- Return the original question and original reference answer fields unchanged.
- Explicitly describe every change to the reference in reference_change_summary.
- Output one valid JSON object. Do not output any text outside the JSON.

III. Strict output structure

{
  "sample_id": "Exactly as provided in the input",
  "augmentation_type": "horizontal_mirror_2d | person_body_viewpoint | subject_attribute | unresolved",
  "decision_reason": "Why this augmentation type is appropriate for the image; for subject_attribute, also explain the reasoning from the indirect attribute to the original target and its uniqueness within the image",
  "original_question": "Return unchanged, character for character",
  "rewritten_question": "The single augmented question",
  "original_reference_answer": "Return unchanged, character for character",
  "rewritten_reference_answer": "The augmented Ref; for subject_attribute and unresolved, it must remain unchanged, character for character",
  "reference_changed": true,
  "reference_change_method": "deterministic_rule | visual_reasoning | unchanged | unresolved",
  "reference_change_summary": "Specify which directions, coordinates, or reference relationships were changed; if unchanged, state that no changes were made",
  "question_requires_human_review": true,
  "reference_requires_human_review": true,
  "target_original": "The original target subject; null if it cannot be reliably extracted",
  "target_rewritten": "For subject_attribute, the indirect semantic or commonsense description that does not rely on appearance and must not contain the original target name; null for other types",
  "viewpoint_person": "The description of the person used for person_body_viewpoint; null for other types",
  "orientation_evidence": "Evidence for the person's body orientation; null for other types",
  "confidence": 0.0,
  "warnings": []
}

Boolean values must be JSON booleans, and confidence must be between 0 and 1. All fields must be present.
\end{Verbatim}
\end{promptbox}

\Needspace{6\baselineskip}
\begin{promptbox}[title={User Prompt},title after break={User Prompt (continued)}]
\begin{Verbatim}[breaklines=true,breaksymbolleft={},breaksymbolright={},fontsize=\small]
Examine the image provided with the message and rewrite the following image-level question and reference answer according to the system rules.

Processing constraints supplied by the program:
1. If routing_constraints.forced_augmentation_type in the input JSON is not null, you must use that augmentation type and must not select another one.
2. If routing_constraints.deterministic_reference_hint is not null, this field contains the mirrored reference answer computed by the program using deterministic rules. rewritten_reference_answer must match this field exactly, character for character.
3. If the fields above are null, the program cannot determine the result, and you must make the decision based on the image and the system rules.
4. Candidate answers will not be provided to you. For mirrored samples, the program will transform the candidate answers using the same reflection rules after you return your output. Do not generate, infer, or output candidate answers.

Input JSON:
{input_json}

Return only one JSON object that strictly follows the structure specified by the system.
\end{Verbatim}
\end{promptbox}

\Needspace{8\baselineskip}
\subsubsection{Whole-Question Caption Inputs}
\label{app:caption-inputs}

The $C_0$, $P$, and $PR$ responses use the same selection rules and JSON output instruction in Appendix~\ref{app:prompt-multiselect}. The $C_0$ responses are reused from the main Base evaluation. The explicit \texttt{reasoning} field in each final JSON response supplies the trajectory used for attribution.

Each intervention presents the image, question, and complete option list,
including ``None of the above options is correct,'' together with the
corresponding captions. The $P$ and $PR$ responses likewise contain
\texttt{reasoning} and \texttt{selected\_options}.

For $P$, the perception caption supplies relevant visual facts about the
target and reference objects, their attributes, counts, visible locations,
and image-plane relations. For $PR$, the same perception caption is
accompanied by a reasoning caption that explains the spatial relations,
reference frames, and inferences relevant to the question. Correctness
labels, the gold answer set, and generation-side audit fields are excluded
from the supplied captions.

Each stage uses a fresh context. The final submitted answer at that stage
determines whether the complete selected set matches the gold answer set.
Only questions that remain incorrect proceed to the next intervention;
correct answers are retained for score aggregation.

\subsubsection{Trajectory-Based Error Attribution Prompt}
\label{app:prompt-attribution}

The following instructions summarize the evaluation of errors in the original
whole-question response, including the applied trajectory routing. $C_0$, $P$, and $PR$ denote the original response,
the response with a perception caption, and the response with both
perception and reasoning captions, respectively. The trajectory comparisons
follow the three branches in Appendix~\ref{app:intervention-protocol}.

\Needspace{6\baselineskip}
\begin{promptbox}[title={Evaluation Instructions},title after break={Evaluation Instructions (continued)}]
\begin{Verbatim}[breaklines=true,breaksymbolleft={},breaksymbolright={},fontsize=\small]
You are an evaluator of errors in multimodal model responses. Using the image, complete question with all options, gold answer set, and full response trajectories, analyze the model's original response as a whole.

[Stages]
C0: The original response.
P: The response after adding the perception reference.
PR: The response after adding both perception and reasoning references.
A response is correct when the complete selected option set matches the gold answer set. Use the final submitted answer at each stage.

[Attribution Method]
1. C0 incorrect, P correct: Compare C0 and P, and attribute errors based on the specific trajectory changes.
2. C0 incorrect, P incorrect, PR correct: Compare C0 with PR. The outcome of P determines this branch, but its trajectory is not supplied for attribution.
3. P and PR both incorrect: Attribute errors using only the image, question, gold answers, and C0 trajectory. Do not use the later trajectories to infer the causes.

[Error Categories]
Perception Errors
P1 Visual Localization: Identifying the wrong target, reference object, or image region.
P2 Visual Attributes: Misreading color, shape, size, texture, or visible state.
P3 Visual Counting: Miscounting objects or tiers, or incorrectly determining an ordinal position.
P4 Two-Dimensional Visual Relations: Misreading left-right, above-below, containment, or relative position in the image plane.
P5 Perceptual Hallucination: Claiming that objects or details exist when they are absent from the image.

Reasoning Errors
R1 Spatial Reasoning: Errors in judging depth, occlusion, orientation, or three-dimensional structure, or in reference-frame transformations or spatial transformations.
R2 Logical and Semantic Reasoning: The relevant facts are correct, but the model makes errors in interpreting option meanings, checking conditions, assessing entailment, ruling out options, or judging compatibility between descriptions.

[Evaluation Requirements]
- Analyze C0 as a whole, considering the complete selected set and full reasoning trajectory. Identify the verifiable errors that account for the incorrect answer set and assign the supported perception or reasoning categories.
- Within this whole-question context, analyze each incorrectly selected or omitted option in C0 and assign the category corresponding to its earliest verifiable error.
- Do not assign an error category solely because the model answers correctly after receiving a particular type of reference information. Specify exactly what changed.
- If the evidence is insufficient, state this explicitly. Do not force a classification or invent intermediate reasoning that the model did not express.

[Output]
Provide one joint analysis for the original whole-question response:
- The errors in the full trajectory and how they affect the final selected set.
- The supported error categories: P1/P2/P3/P4/P5/R1/R2. Do not invent additional error categories.
- Verbatim excerpts from C0 supporting the attribution.
- The relevant trajectory changes. If both interventions fail, state "C0-only analysis".
- An attribution rationale linking the identified errors to the false selections and omissions in the answer set.
\end{Verbatim}
\end{promptbox}

\end{document}